\documentclass[conference]{IEEEtran}
\usepackage{times}
\usepackage{booktabs, amsmath, amssymb, multirow, xcolor}
\usepackage[numbers]{natbib}
\usepackage{multicol}
\usepackage[bookmarks=true]{hyperref}
\usepackage{graphicx}
\usepackage{tabularx,array}

\usepackage{fvextra}
\usepackage{tikz}
\usetikzlibrary{arrows.meta}
\usepackage[most]{tcolorbox}

\definecolor{cardframe}{HTML}{5B6C8F}
\definecolor{cardback}{HTML}{F5F7FB}
\definecolor{wrongback}{HTML}{FBF1F1}
\definecolor{wrongframe}{HTML}{B5545C}
\definecolor{badge}{HTML}{E4E9F2}
\definecolor{good}{HTML}{2E7D4F}
\definecolor{codeback}{HTML}{F7F7F7}
\definecolor{stripnone}{HTML}{D9D9D9}
\definecolor{strippart}{HTML}{F2C57C}
\definecolor{stripsome}{HTML}{7FA7D9}
\definecolor{stripall}{HTML}{2E7D4F}

\newtcolorbox{promptbox}[1][]{breakable, enhanced, colback=codeback, colframe=black!45,
  boxrule=0.4pt, arc=1mm, left=2mm, right=2mm, top=1mm, bottom=1mm,
  title={#1}, fonttitle=\small\bfseries, coltitle=black, colbacktitle=black!10}
\newtcolorbox{qcard}[4]{enhanced, colback=cardback, colframe=cardframe, boxrule=0.5pt,
  arc=1.2mm, left=1.5mm, right=1.5mm, top=1mm, bottom=1mm, fontupper=\footnotesize,
  title={\textbf{#1}\quad #2\hfill{\normalfont turn #3}}, fonttitle=\footnotesize,
  colbacktitle=cardframe!15, coltitle=black,
  after upper={\par\vspace{1.2mm}\noindent\colorbox{badge}{\parbox{\dimexpr\linewidth-2\fboxsep\relax}{\scriptsize\sffamily #4}}}}
\newtcolorbox{qcardwrong}[4]{enhanced, colback=wrongback, colframe=wrongframe, boxrule=0.5pt,
  arc=1.2mm, left=1.5mm, right=1.5mm, top=1mm, bottom=1mm, fontupper=\footnotesize,
  title={\textbf{#1}\quad #2\hfill{\normalfont turn #3}}, fonttitle=\footnotesize,
  colbacktitle=wrongframe!15, coltitle=black,
  after upper={\par\vspace{1.2mm}\noindent\colorbox{wrongframe!10}{\parbox{\dimexpr\linewidth-2\fboxsep\relax}{\scriptsize\sffamily #4}}}}
\newtcolorbox{answercard}[1]{enhanced, breakable, colback=white, colframe=cardframe,
  boxrule=0.6pt, arc=1.2mm, left=2.5mm, right=2.5mm, fontupper=\small,
  title={#1}, fonttitle=\small\bfseries, colbacktitle=cardframe!15, coltitle=black}

\newcommand{\cut}{\,[\,\ldots\,]\,}
\newcommand{\rtag}[1]{\colorbox{badge}{\scriptsize\sffamily #1}}
\newcommand{\ph}[1]{\textcolor{cardframe}{$\langle$\textit{#1}$\rangle$}}
\newcommand{\repourl}{\url{https://github.com/MinahilRaza/sim2realwsp_logs.git}}

\newcommand{\sect}[1]{\par\smallskip\noindent{\footnotesize\sffamily\bfseries #1}\par}
\newcommand{\stripkey}{{\scriptsize
  \tikz\fill[stripnone] (0,0) rectangle (0.22,0.22); no cause identified\quad
  \tikz\fill[strippart] (0,0) rectangle (0.22,0.22); partly identified\quad
  \tikz\fill[stripsome] (0,0) rectangle (0.22,0.22); some causes\quad
  \tikz\fill[stripall] (0,0) rectangle (0.22,0.22); all causes\quad
  \tikz\draw[line width=0.6pt] (0,0) -- (0,0.15); edit saved}}

\definecolor{striphyp}{HTML}{7FA7D9}
\newcommand{\stripkeyreal}{{\scriptsize
  \tikz\fill[stripnone] (0,0) rectangle (0.22,0.22); no hypothesis yet\quad
  \tikz\fill[striphyp] (0,0) rectangle (0.22,0.22); hypothesis stated\quad
  \tikz\draw[line width=0.6pt] (0,0) -- (0,0.15); edit saved}}

\begin{document}

\title{Sim-to-Real Policy Repair using \\ Weight-Space Programming}

\author{
  \IEEEauthorblockN{
    \textbf{Minahil Raza}\textsuperscript{1,\dag},\quad
    \textbf{Yunsen Xing}\textsuperscript{1},\quad
    \textbf{Muhammed Gohar Javed}\textsuperscript{2},\quad
    \textbf{Joni Pajarinen}\textsuperscript{1}
  }
  \IEEEauthorblockA{
    \textsuperscript{1} Aalto University, Finland \quad
    \textsuperscript{2} Electronic Arts, Canada \\
     \textcolor{black!55}
    {\textsuperscript{\dag}Corresponding author: minahil.raza@aalto.fi} \\
    Project page: \url{https://sim2realwsp.pages.dev/}
  }
}

\maketitle

\begin{abstract}
Sim-to-real transfer remains a critical challenge in reinforcement learning for robotics. When policies that perform reliably in simulation fail in the real world, practitioners typically must retrain with modified simulator physics or finetune directly on the robot. Both paths demand heavy engineering effort, and real-world finetuning is often impractical or unsafe. Our hypothesis is that these deployment failures are not random: the sim-to-real gap systematically alters policy observations and action effects, causing the network to fail in structured, localized ways. Given only a small set of logged training and deployment rollouts, we prompt Large Language Models (LLMs) to infer what changed and repair the policy by directly editing its weights without gradient updates, a paradigm known as Weight-Space Programming (WSP). Beyond restoring task success, the resulting edits localize which policy weights and input-output pathways broke under the dynamics shift, offering an interpretable tool for debugging deployed policies. LLM-edited policies outperform finetuned policies under the same rollout budget across all 16 simulated manipulation shift settings and increase real-world task success on a Boston Dynamics Spot by up to 79\%.
\end{abstract}

\IEEEpeerreviewmaketitle

\section{Introduction}

Reinforcement learning (RL) \cite{sutton1998reinforcement, ter2025taxonomy} has become a dominant paradigm for robot learning. Training directly on physical robots is not practical due to sample inefficiency, hardware wear, and safety risks. Therefore, \textbf{sim-to-real transfer} has become the standard recipe: build a simulator, randomize dynamics, train a policy, deploy on the robot, and retrain or finetune upon observing failures. Despite impressive results, the inevitable \textbf{sim-to-real gap} results in sub-optimal policy behavior or, worse, a complete failure in the real world.

To close this gap, practitioners typically combine three complementary strategies, each demanding heavy manual engineering and repeated retraining cycles. First, \textbf{system identification} calibrates simulator physics to match the real world \cite{9341260}, yet exact calibration is brittle as physical dynamics drift across deployment environments. Second, \textbf{domain randomization} varies perception and dynamics during training so that real-world physics falls within the training distribution \cite{tobin2017domain, peng2018sim}, but widening these ranges increases sample complexity and can yield overly conservative behavior or prevent convergence \cite{9981951}. Third, \textbf{real-world finetuning} adapts policies post-training, but requires extensive engineering and manual effort while posing safety risks \cite{peng2020learning}. Hence, bridging the sim-to-real gap involves diagnosing failures by hand, retuning simulation parameters or randomization ranges, and retraining policies across GPU clusters. This workflow is slow and difficult to scale.

Recently, \citet{takehi2026weightspace} introduced Weight-Space Programming (WSP), a paradigm in which a Large Language Model (LLM) directly edits the weights of a neural network without gradient updates. LLMs pair broad pretraining priors with the ability to reason over weight matrices that remain opaque to human engineers. This makes WSP a direct way to address sim-to-real transfer failures. Our hypothesis is that these failures are not random: the sim-to-real gap systematically changes policy observations and action effects, causing the network to fail in structured, localized ways that targeted weight edits can repair. To test this hypothesis, we investigate two research questions:

\begin{itemize}
    \item \textbf{Policy Repair under Sim-to-Real Shifts (RQ1):} Given the weights of an RL policy and a small set of logged training and deployment rollouts, can an LLM edit specific weights and restore deployment performance without gradient updates or additional environment rollouts?

    \item \textbf{Interpretable Failure Localization (RQ2):} Do the resulting weight edits localize which parts of the policy network are affected by the sim-to-real gap, offering interpretable insight into why the policy failed and how it was repaired?
\end{itemize}

Answering these questions points toward a practical workflow for robotics, turning trained policies into inspectable artifacts that practitioners can repair without retraining. We validate our hypothesis on Robosuite \cite{robosuite} manipulation tasks and real-world arm and body control on a Boston Dynamics Spot \cite{bostondynamics_spot} robot. Our results show that targeted weight edits restore deployment performance by \textbf{\boldmath $8\text{ -- }96\%$ (median $15\%$)} in simulation using far fewer rollouts than finetuning, and by up to \textbf{\boldmath $79\%$} in real-robot experiments. Moreover, these edits localize the network parts affected by each dynamics shift.

\begin{figure*}[h]
    \centering
    \includegraphics[width=\textwidth]{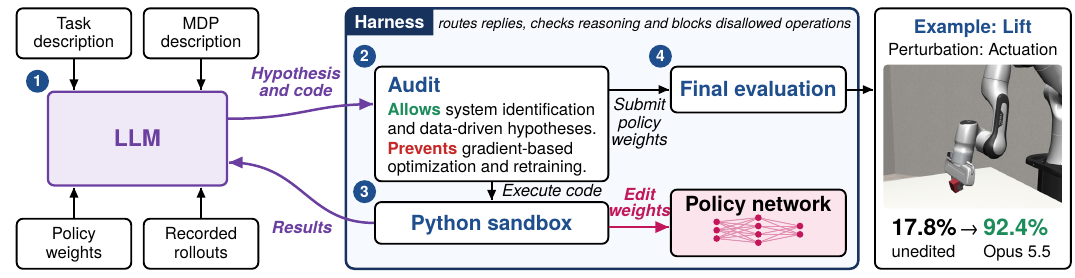}
    \caption{\textbf{Overview of sim-to-real policy repair.} An LLM repairs the policy by editing weights without gradient updates or additional environment rollouts. In each turn: \textbf{(1)} the LLM states a hypothesis and writes a Python code block; \textbf{(2)} the harness checks the reply to verify that the reasoning is physically grounded and prevents disallowed operations; and \textbf{(3)} the Python code inspects rollouts, analyzes weights, or applies weight edits. Steps (1)--(3) are repeated until the LLM gives a final answer. \textbf{(4)} The LLM outputs the repaired policy, which is then evaluated in the deployment environment. The illustrated example shows Opus 5.5 on Lift under an actuation perturbation (3-step execution delay and joint stiffness reduced to 0.75 times the training value), one of the shift-severity settings in Section~\ref{sec:sensitivity}.}

    \label{fig:harness}
\end{figure*}

\section{Related Work}
We review emerging WSP and foundation model-based agentic approaches in robotics.

\subsection{Weight-Space Programming in Robotics} 
WSP treats neural network parameters as an interpretable, editable artifact that LLMs can read, diagnose, and modify directly without gradient optimization \citep{takehi2026weightspace}. In robotics and control, early WSP studies debug and repair robot policies \citep{zhang2026debug, stranghoener2026repairing, oksanen2026tractor}, fix targeted failure cases of vision-language-action models \cite{coelho2026sparks}, and analyze policy parameters directly \citep{fan2026selfupgradingembodiedagents}. While prior work demonstrates the promise of WSP in simulation, evaluating it under sim-to-real gaps is an essential next step to establish its practical value for real-world robotics.

\subsection{Foundation Models and Agentic Approaches} 
Foundation models have increasingly been used to bridge sim-to-real gaps by aligning visual observations using language \citep{yu2024naturallanguagehelpbridge}, synthesizing executable rewards \citep{ICLR2024_9941833e}, generating synthetic transfer data \citep{hua2024gensim2}, and orchestrating automated RL workflows \citep{da2025survey}. More recently, \emph{agentic robotics} \cite{li2026harbor} frameworks are being used to automate the RL task and reward design process in simulation, showing real-world transfer to table-top manipulation tasks. However, these agentic pipelines still require new data and retraining when dynamics shift. Our work complements them as a post-deployment module that repairs policies from logged rollouts.

\section{Sim-to-Real Policy Repair}
Given an RL policy $\pi_\theta$ which suffers from a sim-to-real gap, we study whether an LLM can repair policy degradation in a deployment environment by editing its weights directly using recorded rollouts, without additional environment interaction. 

\subsection{Dynamics Shifts during Sim-to-Real Transfer}
The sim-to-real gap results in dynamics shifts: actuator wear degrades low-level tracking, sensor noise and offsets corrupt state estimates, object geometry and mass changes alter contact dynamics, gripper limits weaken grasps, and middleware delays add latency. These shifts degrade policy performance through undershoot, oscillation, misaligned approaches, slipped grasps, and stale actions.

To evaluate policy repair across distinct dynamics shifts, we construct deployment environments spanning four categories: \textbf{Actuation}, \textbf{Perception}, \textbf{Object}, and \textbf{Grasp} (Table~\ref{tab:shifts_rationale}). This categorization lets us test which shifts an LLM can repair reliably (RQ1) and whether its weight edits localize the resulting failures within the network (RQ2). To isolate the effect of WSP, we restrict the LLM to editing existing policy weights, disallowing gradient updates or architectural additions. The exact shifts applied across each task-perturbation combination are detailed in Appendix \ref{app:details}: Table \ref{tab:perturbations}.

\begin{table}[!htbp]
\centering
\caption{Sim-to-real Dynamics Shifts}

\label{tab:shifts_rationale}
\setlength{\tabcolsep}{2pt}
\scriptsize
\begin{tabular}{l p{0.42\columnwidth} p{0.42\columnwidth}}
\toprule
Shift & Simulation Perturbation & Associated Real-World Challenges \\
\midrule
Actuation & Lower/higher joint stiffness ($k_p$), execution delays, lower damping ($k_d$). & Actuator wear, miscalibrated servo gains, unmodeled motor dynamics. \\
Perception & Target pose offset, noisy readings. & Camera calibration errors, pose-estimation bias, sensor jitter. \\
Object & Out-of-distribution object dimensions, mass and friction. & Unseen object shapes, surface wear, payload shifts. \\
Grasp & Reduced finger force, softer finger pads, heavier load, or slower gripper. & Grip force degradation, equipment wear, sluggish end-effector actuators. \\
\bottomrule

\end{tabular}
\end{table}

\subsection{LLM Prompt and Inputs}
The exact shifts are typically unknown a priori during sim-to-real transfer. Hence, we do not provide them to the LLM in our experiments. We prompt the LLM to repair the policy using analytical weight edits, prohibiting gradient-based or other optimization on the logged rollouts. This constraint ensures that improvements come from physical reasoning over the weights rather than statistical finetuning, which risks overfitting to a small number of trajectories. The prompt also contains:

\begin{itemize}
    \item the task description (objectives);
    \item the Markov decision process (MDP) specification (observation space, action space, and reward function);
    \item the weights $\theta$ of the trained policy;
    \item $100$ rollouts in the training environment and $20$ rollouts in the deployment environment with success labels and episode returns.
\end{itemize}

The details of the LLM prompt are provided in Appendix \ref{app:prompt}.
\providecommand{\appdir}{figures/appendix_samples/}
\begin{figure*}[t]
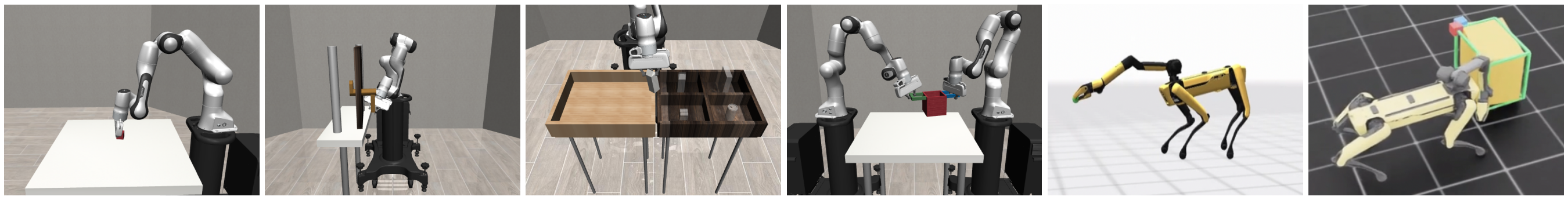

\centering
\setlength{\tabcolsep}{1pt}
\newcommand{\taskimg}[1]{\includegraphics[width=0.16\linewidth,height=0.12\linewidth]{\appdir img/#1}}
\begin{tabular}{@{}cccccc@{}}
\taskimg{lift.png} & \taskimg{door.png} & \taskimg{pick_place.png} & \taskimg{two_arm_lift.png} &
\taskimg{spot_pose_reach.png} & \taskimg{spot_push_box.png}
\end{tabular}
\caption{Left to right: four simulated Robosuite tasks (Lift, Door, PickPlace, and TwoArmLift) followed by two real-robot tasks on Spot (Whole-body End-effector Pose Tracking and Box Pushing). Real robot policies are trained in Isaac Lab and deployed on a Boston Dynamics Spot robot.}
\label{fig:tasks}
\end{figure*}
\subsection{Harness and Iterative Repair Loop}

We run each LLM in a standardized harness \citep{harness} that governs multi-turn code execution, feedback, and rule verification, ensuring fair comparisons across LLM families without confounding effects from prompting, tool access, context-window size, or memory leakage across repeated runs. During a policy repair run, the LLM builds on prior reasoning and code outputs to repair the policy over multiple turns. Because LLMs often bundle multiple steps in a single response, which may obscure why an edit was chosen, we maintain an auditable reasoning trace through a strict \textbf{one-action-per-turn protocol}: each turn must begin with a \textbf{hypothesis}, followed by a single Python code block performing one action (such as inspecting weights $\theta$, comparing rollouts, or updating weights) to validate or reject it. Before execution, the harness checks each reply for compliance; responses that omit a hypothesis, break the required format, or contain gradient updates are rejected without consuming a code execution. Each run is capped at $120$ code executions and $150$ turns, providing headroom for rejected replies without expanding the effective execution budget. Validated code executes inside a network- and GPU-free \emph{bubblewrap sandbox} \citep{bubblewrap} with read-only data access and per-call limits of $300$\,s, $16$\,GB RAM, and $10{,}000$ output characters, preventing external optimization tools so the LLM must derive weight edits through reasoning.

\newcommand{\ci}[1]{\scalebox{0.8}{{\scriptsize[#1]}}}

\newcommand{\sd}[1]{{\fontsize{5.6pt}{6.5pt}\selectfont$\pm$#1}}

\begin{table*}[t]
\centering
\caption{Deployment success rate (SR) across Simulated Perturbations in Robosuite for unedited, LLM-edited ($95\%$ Wilson CIs; API cost in USD), and Finetuned policies (mean $\pm$ std over 3 seeds). Bold indicates the highest SR at the $20$-episode budget.}

\label{tab:wsp_all_tasks}
\setlength{\tabcolsep}{3.2pt}
\footnotesize
\begin{tabular}{lc cc cc cc cc ccc}
\toprule
& Unedited & \multicolumn{2}{c}{Opus 5.5} & \multicolumn{2}{c}{Sonnet 5.5} & \multicolumn{2}{c}{Fable 5.1} & \multicolumn{2}{c}{Fable 5.2} & \multicolumn{3}{c}{Finetuned for $N$ episodes} \\
\cmidrule(lr){2-2} \cmidrule(lr){3-4} \cmidrule(lr){5-6} \cmidrule(lr){7-8} \cmidrule(lr){9-10} \cmidrule(lr){11-13}
Shift & SR & SR & Cost & SR & Cost & SR & Cost & SR & Cost & $N{=}20$ & $N{=}200$ & $N{=}1000$ \\
\midrule
\multicolumn{13}{l}{\textbf{Lift}} \\
Actuation  & 0.80 \ci{0.76, 0.83} & \textbf{0.93} \ci{0.91, 0.95} & \$7.73 & 0.89 \ci{0.86, 0.92}          & \$2.07 & 0.57 \ci{0.53, 0.62}          & \$8.64 & 0.88 \ci{0.85, 0.91}          & \$8.82 & 0.81 \sd{0.02} & 0.90 \sd{0.01} & 0.93 \sd{0.01} \\
Perception & 0.80 \ci{0.77, 0.84} & \textbf{0.91} \ci{0.88, 0.93} & \$2.13 & \textbf{0.91} \ci{0.88, 0.93} & \$0.71 & \textbf{0.91} \ci{0.88, 0.93} & \$3.99 & \textbf{0.91} \ci{0.88, 0.93} & \$5.57 & 0.80 \sd{0.02} & 0.84 \sd{0.02} & 0.91 \sd{0.04} \\
Object     & 0.79 \ci{0.75, 0.83} & 0.83 \ci{0.80, 0.86}          & \$7.37 & 0.84 \ci{0.81, 0.87}          & \$5.29 & \textbf{0.90} \ci{0.88, 0.93} & \$24.14 & 0.87 \ci{0.83, 0.89}          & \$11.55 & 0.79 \sd{0.03} & 0.87 \sd{0.01} & 0.89 \sd{0.03} \\
Grasp      & 0.84 \ci{0.81, 0.87} & 0.86 \ci{0.83, 0.89}          & \$7.87 & 0.89 \ci{0.86, 0.91}          & \$7.49 & 0.92 \ci{0.89, 0.94}          & \$20.50 & \textbf{0.98} \ci{0.96, 0.99} & \$33.56 & 0.86 \sd{0.02} & 0.83 \sd{0.04} & 0.92 \sd{0.04} \\
\midrule
\multicolumn{13}{l}{\textbf{Door}} \\
Actuation  & 0.82 \ci{0.78, 0.85} & 0.93 \ci{0.91, 0.95}          & \$10.04 & 0.58 \ci{0.54, 0.62}          & \$5.37 & 0.66 \ci{0.62, 0.70}          & \$7.85 & \textbf{0.94} \ci{0.91, 0.95} & \$33.56 & 0.87 \sd{0.02} & 0.99 \sd{0.01} & 0.97 \sd{0.02} \\
Perception & 0.80 \ci{0.76, 0.83} & \textbf{0.96} \ci{0.94, 0.97} & \$2.40 & \textbf{0.96} \ci{0.94, 0.97} & \$0.77 & 0.93 \ci{0.91, 0.95}          & \$5.37 & \textbf{0.96} \ci{0.94, 0.97} & \$4.36 & 0.89 \sd{0.03} & 0.95 \sd{0.05} & 0.98 \sd{0.01} \\
Object     & 0.04 \ci{0.03, 0.06} & 0.47 \ci{0.43, 0.52}          & \$8.16 & 0.21 \ci{0.18, 0.25}          & \$3.33 & \textbf{1.00} \ci{0.99, 1.00} & \$23.35 & 0.92 \ci{0.89, 0.94}          & \$37.27 & 0.13 \sd{0.01} & 0.95 \sd{0.08} & 1.00 \sd{0.00} \\
Grasp    & 0.87 \ci{0.84, 0.90} & \textbf{0.95} \ci{0.93, 0.97} & \$7.69 & 0.94 \ci{0.92, 0.96}          & \$5.96 & 0.76 \ci{0.72, 0.79}          & \$29.78 & 0.94 \ci{0.92, 0.96}          & \$38.11 & 0.90 \sd{0.06} & 0.92 \sd{0.05} & 0.98 \sd{0.02} \\
\midrule
\multicolumn{13}{l}{\textbf{PickPlace}} \\
Actuation  & 0.36 \ci{0.32, 0.40} & 0.71 \ci{0.67, 0.75}          & \$10.94 & 0.49 \ci{0.44, 0.53}          & \$3.02 & \textbf{0.73} \ci{0.69, 0.76} & \$24.99 & 0.71 \ci{0.67, 0.75}          & \$14.17 & 0.30 \sd{0.02} & 0.36 \sd{0.06} & 0.58 \sd{0.12} \\
Perception & 0.54 \ci{0.50, 0.59} & 0.86 \ci{0.83, 0.89}          & \$2.15 & \textbf{0.88} \ci{0.84, 0.90} & \$0.93 & \textbf{0.88} \ci{0.85, 0.91} & \$5.31 & 0.87 \ci{0.84, 0.90}          & \$3.78 & 0.58 \sd{0.01} & 0.63 \sd{0.07} & 0.76 \sd{0.07} \\
Object     & 0.77 \ci{0.74, 0.81} & \textbf{0.86} \ci{0.82, 0.88} & \$11.88 & 0.47 \ci{0.43, 0.52}          & \$4.06 & 0.56 \ci{0.52, 0.61}          & \$11.06 & \textbf{0.86} \ci{0.83, 0.89} & \$42.77 & 0.79 \sd{0.01} & 0.80 \sd{0.01} & 0.87 \sd{0.01} \\
Grasp      & 0.40 \ci{0.36, 0.45} & 0.61 \ci{0.57, 0.65}          & \$9.41 & 0.54 \ci{0.50, 0.59}          & \$7.48 & 0.30 \ci{0.26, 0.34}          & \$8.85 & \textbf{0.69} \ci{0.64, 0.73} & \$34.81 & 0.44 \sd{0.01} & 0.51 \sd{0.04} & 0.56 \sd{0.07} \\
\midrule
\multicolumn{13}{l}{\textbf{TwoArmLift}} \\
Actuation  & 0.54 \ci{0.49, 0.58} & 0.58 \ci{0.53, 0.62}          & \$7.09 & 0.81 \ci{0.77, 0.84}          & \$3.81 & 0.65 \ci{0.61, 0.69}          & \$7.62 & \textbf{0.91} \ci{0.88, 0.93} & \$19.90 & 0.56 \sd{0.03} & 0.63 \sd{0.04} & 0.80 \sd{0.04} \\
Perception & 0.79 \ci{0.75, 0.82} & 0.90 \ci{0.87, 0.92}          & \$2.30 & \textbf{0.91} \ci{0.88, 0.93} & \$1.14 & 0.90 \ci{0.87, 0.92}          & \$4.64 & 0.89 \ci{0.86, 0.92}          & \$4.54 & 0.80 \sd{0.03} & 0.89 \sd{0.03} & 0.73 \sd{0.07} \\
Object     & 0.37 \ci{0.33, 0.41} & 0.55 \ci{0.51, 0.60}          & \$18.16 & 0.28 \ci{0.25, 0.33}          & \$7.30 & \textbf{0.73} \ci{0.69, 0.77} & \$33.08 & 0.49 \ci{0.45, 0.54}          & \$40.92 & 0.37 \sd{0.03} & 0.39 \sd{0.01} & 0.54 \sd{0.02} \\
Grasp      & 0.79 \ci{0.75, 0.83} & 0.83 \ci{0.79, 0.86}          & \$12.45 & 0.88 \ci{0.85, 0.91}          & \$2.33 & \textbf{0.96} \ci{0.94, 0.97} & \$8.98 & 0.90 \ci{0.88, 0.93}          & \$14.14 & 0.79 \sd{0.01} & 0.84 \sd{0.06} & 0.85 \sd{0.03} \\
\bottomrule
\end{tabular}
\end{table*}

\section{Simulation Experiments}
\label{sec:sim_experiments}
We evaluate policy repair under the four shift categories in Table~\ref{tab:shifts_rationale} across four Robosuite \citep{robosuite} manipulation tasks: \textbf{Lift} (lifting a cube), \textbf{Door} (opening a door), \textbf{PickPlace} (picking and placing a carton), and \textbf{TwoArmLift} (lifting a pot with two arms), shown in Figure \ref{fig:tasks}. To reflect realistic sim-to-real gaps, each shift combines multiple interacting dynamics discrepancies. For \textbf{TwoArmLift}, we also test whether the LLM localizes and repairs cross-arm imbalances caused by asymmetric shifts applied to one arm. For each task, we train a two-layer multilayer perceptron (MLP) arm-control policy with $256$ hidden units per layer using Proximal Policy Optimization (PPO) \citep{ppo}. We then apply shifts in the deployment environments and repair the policy with an LLM. We evaluate four LLMs in our experiments: Opus 5.5, Sonnet 5.5, Fable 5.1, and Fable 5.2. We also provide additional details of the tasks and experimental setup in Appendix \ref{app:details}.

\subsection{Quantitative Results}
We compare each LLM-edited policy against the original policy and a policy finetuned directly in the deployment environment (Table~\ref{tab:wsp_all_tasks}). For the finetuned baseline, we finetune across three seeds and report the mean deployment success rate (SR) evaluated over $500$ episodes. For each LLM, we perform one repair run, evaluate the resulting policy over $500$ deployment episodes, and report its SR with $95\%$ Wilson confidence intervals (CIs) alongside its inference cost (i.e., the cost of API tokens used) in US dollars. Across all $16$ task-shift settings, WSP outperforms $20$-episode PPO finetuning in every case ($16/16$), surpasses $200$-episode finetuning in $15/16$ settings, and matches or exceeds $1000$-episode finetuning in $12/16$ settings, improving deployment SRs by a median of $15\%$ (and up to $96\%$), directly confirming that offline weight edits can restore deployment performance across diverse dynamics shifts (RQ1). While WSP is already more sample-efficient than finetuning in the low-rollout regime, its primary advantage is avoiding the costly and risky engineering effort of real-world finetuning.

\begin{figure*}[h]
    \centering
    
    \includegraphics[width=\textwidth]{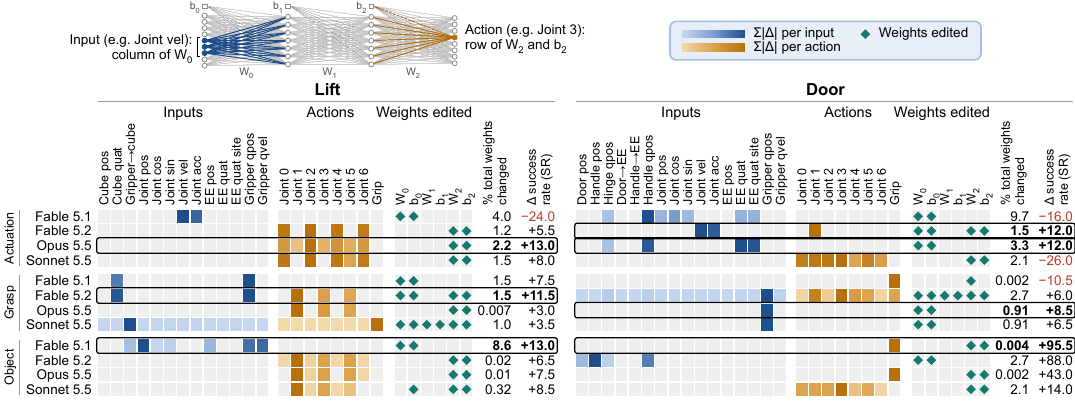}
    
    \caption{\textbf{Policy weights modified by the LLMs} across different simulated perturbations for the Lift and Door tasks.}
    \label{fig:footprint_lift_door}
   
\end{figure*}
\subsection{Qualitative Analysis of Selected Repairs}
\label{sec:qualitative}
We examine two cases to understand how each LLM diagnosed the dynamics perturbations and why certain repairs succeeded or failed. Figure~\ref{fig:footprint_lift_door} illustrates how each LLM localizes the failure within the policy network and modifies specific neurons to compensate for the shift. We provide detailed case studies in Appendix \ref{app:cases}.

\textbf{Lift: Actuation Perturbation.} We introduce a $100$\,ms action execution delay and halve the $k_p$, causing the policy to over-correct before earlier commands are executed. This produces slow lateral oscillations and frequent gripper switching ($7.18$ flips per episode), causing the robot to drop the cube in $18\%$ of the deployment episodes. Three LLMs repaired the policy (Opus 5.5, Sonnet 5.5, and Fable 5.2). Each identified both shifts from the logged rollouts. \textit{\textbf{They traced the failure to the same mechanism: under delay, high-gain feedback on the wrist and redundant joints (joints $0, 2, 4,$ and $6$) turns into slow oscillations that cause the gripper to close too high or open during the hold.}} Accordingly, all three lowered loop gain by scaling arm output weights (Figure~\ref{fig:footprint_lift_door}). Opus 5.5 scaled all seven joints, while Fable 5.2 and Sonnet 5.5 scaled only these joints and joint $5$ ($0, 2, 4, 5, 6$). These edits restored deployment SR and cut gripper switching to $2.3\text{--}2.8$ flips/episode and cube drops to $6\text{--}10\%$ without modifying gripper weights, confirming that gripper instability stemmed from arm oscillation. In contrast, Fable 5.1 detected the halved stiffness ($0.71\times$ descent speed) but missed the delay. Attributing gripper instability to velocity and acceleration feedback on joints $0, 2, 4, 5, 6$, it zeroed those inputs and scaled velocity inputs for joints $1$ and $3$, resulting in a drop in SR.

\textbf{Door: Object Perturbation.}
We replace the rectangular door handle with a round bar, lowering the SR from $95.2\%$ to $4.0\%$ in the deployment environment. During training, the flat rectangular lever sat squarely between the gripper pads and physically kept the fingers apart during contact, so the policy never learned to actively hold them open. In the perturbed environment, however, the curved bar cannot keep the fingers apart, requiring the policy to actively hold its gripper open to maintain contact. Instead, the fingers gradually close and slip off the handle. In training, the policy had exploited a ``hacky'' shortcut, relying on finger width as a cue to trigger arm rotation. Therefore, it stops turning and pulling the door handle once the gripper fingers close.

None of the four LLMs directly identified the rounded handle shape, yet their repair performance depended on whether they recognized how the closing fingers caused the arm to stop turning \textit{(recognizing the effect of the underlying cause)}. Although Fable 5.1 blamed a stiffer handle joint that springs back and Opus 5.5 a return spring, both detected early closure and edited just $1\text{--}2$ weights and one bias in the gripper output row (Figure~\ref{fig:footprint_lift_door}), reusing hidden units to hold fingers open without touching arm weights. Fable 5.1 opened the fingers during approach ($100.0\%$ SR), whereas Opus 5.5 waited until after approach ($47.4\%$ SR). Conversely, Fable 5.2 blamed a shorter lever and edited $8$ input columns to shift the handle inward ($91.8\%$ SR). While this edit improves the SR, it also overfits the policy to the perturbed geometry. Sonnet 5.5 blamed a stronger return spring despite noting finger-width recovery, editing arm output rows ($21.0\%$ SR).

\textbf{Key Takeaways.}
Across both cases, successful repairs consistently localized the network pathway governing closed-loop failure (RQ2). Conversely, misdiagnosis or ignoring internal causal pathways led to destructive or sub-optimal edits.

\subsection{Sensitivity to Shift Severity}
\label{sec:sensitivity}

We conduct a sensitivity study on the \textbf{Lift} task under actuation shifts, varying two control parameters across $10$ combinations: joint proportional stiffness $k_p$ (decreasing $k_p$ produces softer, sluggish arm motion, whereas increasing $k_p$ produces stiffer tracking prone to overshoot and oscillation) and action execution delay. Repairing these policies with Opus 5.5 ($3$ runs per parameter combination) improves deployment SR in $27$ of $30$ runs (RQ1), with the $3$ regressions averaging only $-2.67$ percentage points. Notably, the LLM consistently localized and edited neurons in the same region of the policy network across all $30$ runs (RQ2). This shows that when a deployed policy fails under a dynamics shift, even a small set of logged rollouts carries enough signal for the LLM to pinpoint which neurons and output channels are affected. Consequently, the resulting weight edits offer interpretable insights into both why the policy degraded and how the repair restores closed-loop behavior, rather than acting as an opaque parameter update. The runs in which the repair failed to help share a correct diagnosis and the same edited output rows as the successful repeats; they differ in the magnitude of the edit. All three regressions occur under mild shifts, where the unedited policy still succeeds in $75\text{--}78\%$ of episodes. Without delay, one run amplified all arm outputs by $1.8\times$ to compensate for the softer controller ($-2.8$ points), whereas the other two runs rescaled the joint-velocity inputs instead ($+12$ and $+13$ points). Under the $100$\,ms delay with $1.25\times k_p$, two runs scaled the oscillating joints to $0.20\text{--}0.25\times$ and additionally attenuated the shoulder and elbow pitch joints ($1$ and $3$), which drive the descent to the cube, to about $0.5\text{--}0.6\times$ ($-4.2$ and $-1.0$ points). The successful run kept these joints at $0.85\times$ ($+11.8$ points). The two weakest repairs under the $150$\,ms delay ($29\%$ and $38\%$ SR) likewise attenuated joints $1$ and $3$ to $0.25\text{--}0.5\times$, whereas their stronger repeats kept them at $0.7\text{--}1.0\times$. Since the LLM calibrates edit magnitudes against a surrogate model fitted to the logged rollouts, which does not capture cube contact or gripper dynamics, failure localization is consistent but the edit magnitude can over- or under-correct. Evaluating a few candidate magnitudes in closed loop would address this limitation.

\begin{figure}[t]
    \centering
    \includegraphics[width=\columnwidth]{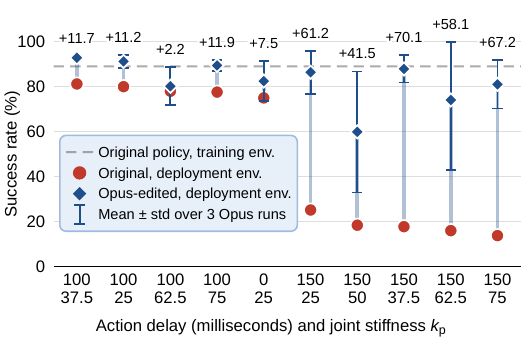}
    
    \caption{\textbf{Sensitivity of policy repair to actuation perturbation severity on the Lift task.} Deployment success rates (SR) of the unedited policy and the Opus-edited policy across actuation shifts.}
    \label{fig:sensitivity_actuation}
    
\end{figure}

\section{Real Robot Experiments}

We evaluate WSP on a Boston Dynamics Spot equipped with an arm across two whole-body manipulation tasks. For both tasks, we train a three-layer MLP policy ($512$, $256$, and $128$ hidden units) with PPO in Isaac Lab \citep{mittal2023orbit} and deploy it zero-shot to the robot. We collect $20$ robot rollouts together with $100$ simulation rollouts for each task.

\subsection{Whole-body End-effector Pose Tracking} 
Adopting the task formulation from \citet{portela2025whole}, in each episode the robot is assigned a random target goal and must coordinate its arm and body pose to bring the end-effector within $2$\,cm of the goal and hold it there for 1 second. 
The policy takes a $240$-dimensional input comprising robot proprioception, the target goal, and a history of previous states, actions, and fingertip errors, and outputs $6$ arm joint targets and $3$ body commands (pitch, roll and height). Although the policy achieves a $94\%$ SR in simulation, real-world deployment degrades severely: the arm oscillates around the goal with persistent overshoot, inducing whole-body shaking. For each LLM, we perform $3$ independent repair runs (yielding $3$ edited policies) and evaluate each edited policy across $3$ hardware trials of $20$ uniformly sampled goals ($3 \times 3$ trials per LLM; see Table~\ref{tab:spot_reach}). Every evaluated LLM improves over the unedited policy ($21.0\%$ SR), increasing deployment SR by an average of $52.6$ percentage points and demonstrating offline policy repair on physical hardware (RQ1). Opus 5.5 performs best, achieving a $100\%$ SR ($20.0/20$) while halving end-effector position error and reducing tip oscillation by over $92\%$. Interestingly, all LLMs pinpoint the same underlying cause of the shaking:
\textit{\textbf{``The policy fails on the real robot because the robot arm responds about $0.08$\,s later to small, fast commands than the training arm did. This delay turns the policy's reaction to changes in arm velocity (an acceleration-like feedback) into a $\sim 4.5$\,Hz oscillation around the goal.''}}

\begin{table*}[!ht]
\centering
\caption{Real-world Spot pose-tracking results (mean $\pm$ std across $3$ runs per policy). Bold indicates the best result per metric.}
\label{tab:spot_reach}
\setlength{\tabcolsep}{4pt}
\scriptsize
\begin{tabular}{lccccc}
\toprule
Metric & Unedited & Opus 5.5 & Sonnet 5.5 & Fable 5.1 & Fable 5.2 \\
\midrule
Success ($<2$\,cm, /20) $\uparrow$ & 4.2\sd{0.3} & \textbf{20.0}\sd{0.0} & 14.0\sd{5.6} & 19.5\sd{0.7} & 5.4\sd{2.5} \\
Position Error (cm) $\downarrow$& 1.53\sd{0.05} & \textbf{0.73}\sd{0.04} & 1.53\sd{0.68} & 0.79\sd{0.13} & 2.32\sd{0.36} \\
Oscillation (mm) $\downarrow$& 9.60\sd{0.31} & 0.71\sd{0.13} & 0.58\sd{0.04} & 0.71\sd{0.39} & \textbf{0.49}\sd{0.08} \\
\bottomrule
\end{tabular}
\end{table*}
\begin{table*}[!htpb]
\centering
\caption{Real-world Spot box-pushing results over $20$ goals (mean $\pm$ std across $3$ runs per policy). Bold indicates the best result per metric.}
\label{tab:spot_push}
\setlength{\tabcolsep}{4pt}
\scriptsize
\begin{tabular}{lccccc}
\toprule
Metric & Unedited & Opus 5.5 & Sonnet 5.5 & Fable 5.1 & Fable 5.2 \\
\midrule
Success (\%) $\uparrow$ & 85\sd{0.0} & 93.3\sd{11.5} & \textbf{100.0}\sd{0.0} & \textbf{100.0}\sd{0.0} & \textbf{100.0}\sd{0.0} \\
No-Overshoot Episodes (\%) $\uparrow$ & 21.1\sd{10.0} & 53.3\sd{15.3} & \textbf{60.0}\sd{17.3} & 24.3\sd{12.9} & 32.4\sd{9.2} \\
Total Overshoots $\downarrow$ & 27.0\sd{1.0} & 19.3\sd{3.1} & \textbf{17.3}\sd{2.3} & 36.0\sd{19.1} & 27.7\sd{9.3} \\
\bottomrule

\end{tabular}
\end{table*}

\subsection{Box Pushing} 

The policy controls Spot's arm and body to push a box to a random target pose (position and orientation). The policy takes a $46$-dimensional input comprising robot proprioception, previous actions, and relative box and goal poses, and outputs $5$ arm joint targets alongside $3$ body velocity commands ($v_x$, $v_y$, and yaw rate). Although the policy transfers reasonably well to Spot, it frequently pushes the box past the goal (overshooting), forcing the robot to walk around to the other side and push it back. We repair the policy with each of the four LLMs. Opus 5.5 traces the overshooting to two body-control discrepancies: \textit{\textbf{the real controller clips body velocity commands to half the training limit and responds 2 to 4 times more slowly. Because the policy frequently saturates its velocity outputs, this clipping distorts the executed motion direction by amplifying forward/backward motion ($v_x$) relative to strafing and turning; combined with the response lag, this causes the robot to lose forearm contact and push the box past the target yaw}}. Opus 5.5 and Sonnet 5.5 apply the same core edit in all six runs: they halve the three body-velocity outputs and double the matching previous-action inputs, so that Spot executes half of the trained command in the intended direction; four of these runs add smaller input-side corrections. Fable 5.1 applies the same rescaling in two runs (while additionally anticipating the slower response and correcting body pitch in its inputs) and edits the perceived box position in its third run; Fable 5.2 applies the velocity rescaling in two runs, whereas in its remaining run it only anticipates the slower response and leaves the clipped velocity commands unchanged. We evaluate each edited policy on Spot over the same $20$ goals (Table~\ref{tab:spot_push}). Sonnet 5.5 and both Fable LLMs reach every goal, against $85\%$ for the unedited policy, while Opus 5.5 succeeds in $93.3\%$. Opus 5.5 and Sonnet 5.5 also substantially reduce goal overshooting ($53\text{--}60\%$ no-overshoot episodes vs.\ $21.1\%$).

\begin{figure*}[t]
    \centering
    \includegraphics[width=\textwidth]{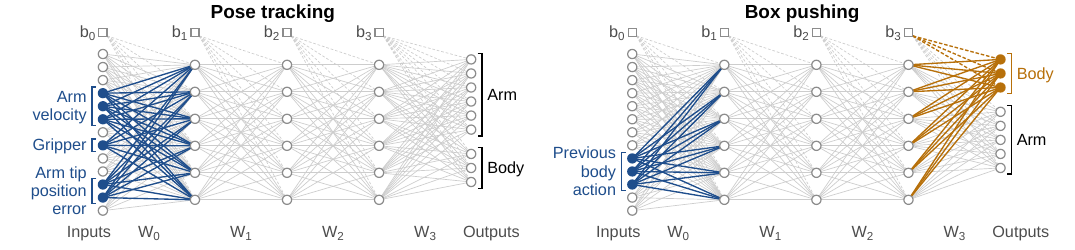}
    \caption{\textbf{Failure localization by Opus 5.5 on the two Spot tasks.} The network schematics show the weights Opus 5.5 edits: blue marks targeted edits to the input layer; orange marks targeted edits to the output layer; grey weights are unchanged. \textbf{Pose tracking (left):} Opus 5.5 localizes the oscillation around the goal to the \emph{arm} velocity feedback. The real arm responds later to small, fast commands. It scales the arm joint and fingertip velocity history by $0.3$, removes the velocity of the rattling gripper finger, and amplifies the arm tip position error by $1.35$ to keep the pull toward the goal; no output weights change. \textbf{Box pushing (right):} Opus 5.5 localizes the overshooting to the \emph{body} pathway. The real controller clips body velocity commands to half the training limit, so it halves the three body-velocity outputs and doubles the matching previous-action inputs, keeping the policy's view of its own command consistent with what Spot executes; the arm outputs are untouched.}
    \label{fig:nn_opus_localize}
\end{figure*}

\textbf{Localizing Failure to Body or Arm Control in Loco-Manipulation.} Across both real-robot tasks, the policies output arm joint targets and body commands, so a repair must first determine which command path fails on the hardware (Figure~\ref{fig:nn_opus_localize}). Across all $24$ real-robot repair runs ($3$ runs per LLM per task), each LLM attributes the degradation to a single pathway and restricts its edits to the corresponding part of the network. For pose tracking, all $12$ runs trace the oscillation to the arm command path, diagnosing the delayed actuation and damping the velocity feedback so the arm tracks the goal stably. Accordingly, all $12$ edits modify only the first-layer weights of the arm joint-velocity and fingertip-velocity inputs, and $8$ of them also increase the weights on the fingertip-error inputs.

For box pushing, $11$ of $12$ runs localize the overshooting to the body command path, where the deployment controller clips velocity commands to half the training limit and the body responds 2 to 4 times more slowly. In $10$ of these runs, the LLMs scale the body velocity outputs to the deployment limit and rescale the matching previous-action inputs so that the network's internal computation remains unchanged. The remaining body-path run (Fable 5.2) instead edits only the body-velocity inputs to anticipate the slower response, which leads to higher velocity commands and increased overshooting. Although the LLMs also note arm-side discrepancies, such as a sagging shoulder and a longer physical gripper, no box-pushing edit modifies an arm output. The sole exception to body-path localization (Fable 5.1) attributes the overshooting to a $0.13$\,m offset in the motion-capture frame and corrects the perceived box position instead.

Together, these real-world loco-manipulation results show that LLMs can localize failure pathways not only in fixed-base robot arms, but also in coupled mobile manipulators. This supports our core hypothesis that sim-to-real discrepancies produce systematic, diagnosable failures: the LLM reliably attributes distinct failure modes to specific parts of the policy across individual joints, arm dynamics, and body control (RQ2). More broadly, this capability suggests that WSP can extend to more complex, high-degree-of-freedom robot morphologies such as humanoids.

\section{Conclusion and Future Work}
\label{sec:conclusion}

We show that LLMs can repair deployed RL policies using Weight-Space Programming (WSP) from a small set of logged rollouts, without gradient updates or additional environment interaction. These edits restore deployment performance while localizing affected parts of the policy network across simulation and real-world experiments. 

Although this work focuses on sim-to-real transfer for RL policies, the underlying WSP workflow is agnostic to how a policy is trained. Data-driven policies, including imitation learning policies and vision-language-action (VLA) models, similarly encounter distribution shifts upon deployment. Because WSP requires only the policy weights and a small set of logged nominal and deployment rollouts, the same offline repair loop can localize and correct such failures without collecting new demonstrations or retraining, building on preliminary evidence that WSP can repair targeted VLA failure cases~\citep{coelho2026sparks}.

This work can be extended into an agentic harness that automates the real-to-sim and sim-to-real pipelines. The agentic harness can tune a simulator for closed-loop hypothesis testing from a few demonstrations (system identification). Then, it can train policies which can be deployed and repaired using LLMs. Looking ahead, such agentic workflows could help practitioners inspect and repair policies in minutes instead of hours of system identification, finetuning and retraining.

\section*{Acknowledgments}
This research was supported by the European Union's Horizon Europe research and innovation program under grant agreement No. 101189836 (XSCAVE). We acknowledge the use of the MIDAS infrastructure at the Aalto School of Electrical Engineering for the robot experiments.

\bibliographystyle{plainnat}
\bibliography{references}

@book{sutton1998reinforcement,
  title     = {{Reinforcement Learning: An Introduction}},
  author    = {Sutton, Richard S. and Barto, Andrew G.},
  year      = {1998},
  publisher = {MIT Press},
  address   = {Cambridge, MA}
}

@article{ter2025taxonomy,
  title   = {{Taxonomy and Trends in Reinforcement Learning for Robotics and Control Systems: A Structured Review}},
  author  = {Ter, Kumater and Adetifa, Abolanle and Udekwe, Daniel},
  journal = {arXiv preprint arXiv:2510.21758},
  year    = {2025}
}

@article{da2025survey,
  title   = {{A Survey of Sim-to-Real Methods in RL: Progress, Prospects and Challenges with Foundation Models}},
  author  = {Da, Longchao and Turnau, Justin and Kutralingam, Thirulogasankar Pranav and Velasquez, Alvaro and Shakarian, Paulo and Wei, Hua},
  journal = {arXiv preprint arXiv:2502.13187},
  year    = {2025}
}

@inproceedings{tobin2017domain,
  title     = {{Domain Randomization for Transferring Deep Neural Networks from Simulation to the Real World}},
  author    = {Tobin, Josh and Fong, Rachel and Ray, Alex and Schneider, Jonas and Zaremba, Wojciech and Abbeel, Pieter},
  booktitle = {{IEEE/RSJ International Conference on Intelligent Robots and Systems (IROS)}},
  year      = {2017}
}

@inproceedings{peng2018sim,
  title     = {{Sim-to-Real Transfer of Robotic Control with Dynamics Randomization}},
  author    = {Peng, Xue Bin and Andrychowicz, Marcin and Zaremba, Wojciech and Abbeel, Pieter},
  booktitle = {{IEEE International Conference on Robotics and Automation (ICRA)}},
  year      = {2018}
}

@inproceedings{9981951,
  author    = {Josifovski, Josip and Malmir, Mohammadhossein and Klarmann, Noah and Žagar, Bare Luka and Navarro-Guerrero, Nicolás and Knoll, Alois},
  booktitle = {{IEEE/RSJ International Conference on Intelligent Robots and Systems (IROS)}},
  title     = {{Analysis of Randomization Effects on Sim2Real Transfer in Reinforcement Learning for Robotic Manipulation Tasks}},
  year      = {2022}
}

@inproceedings{9341260,
  author    = {Kaspar, Manuel and Muñoz Osorio, Juan D. and Bock, Juergen},
  booktitle = {{IEEE/RSJ International Conference on Intelligent Robots and Systems (IROS)}},
  title     = {{Sim2Real Transfer for Reinforcement Learning without Dynamics Randomization}},
  year      = {2020}
}

@article{peng2020learning,
  title   = {{Learning Agile Robotic Locomotion Skills by Imitating Animals}},
  author  = {Peng, Xue Bin and Coumans, Erwin and Zhang, Tingnan and Lee, Tsang-Wei and Tan, Jie and Levine, Sergey},
  journal = {arXiv preprint arXiv:2004.00784},
  year    = {2020}
}

@misc{takehi2026weightspace,
  title        = {{Sparks of Weight-Space Programming: LLMs Can Natively Read and Write Neural Network Weights}},
  author       = {Takehi, Rikiya and Teoh, Jayden and Zhang, Alex and Khattab, Omar},
  year         = {2026},
  month        = {November},
  howpublished = {\url{https://rikiyat.github.io/blog/weight-space-programming/}},
  note         = {MIT CSAIL research blog}
}

@online{stranghoener2026repairing,
  author = {Stranghöner, Jannick and Hartmann, Philipp and Störck, Felix and Hammer, Barbara and Neumann, Klaus},
  title  = {{Repairing Robot Policies with Weight Space Programming}},
  date   = {2026-11-11},
  year   = {2026},
  month  = {November},
  url    = {https://jstranghoener.github.io/blog/robotic-weight-space-programming/}
}

@article{zhang2026debug,
  title   = {{Can LLMs Debug Robots by Editing Their Weights?}},
  author  = {Zhang, Jusheng and Wang, Keze and Lin, Liang},
  journal = {arXiv preprint arXiv:2611.09376},
  year    = {2026}
}

@article{oksanen2026tractor,
  title   = {{Weight-Space Programming for Tractor Guidance Controller: Large Language Models Natively Write Neural Network Weights That Steer a Real Tractor}},
  author  = {Oksanen, Timo},
  journal = {arXiv preprint arXiv:2611.21958},
  year    = {2026}
}

@article{yu2024naturallanguagehelpbridge,
  title   = {{Natural Language Can Help Bridge the Sim2Real Gap}},
  author  = {Albert Yu and Adeline Foote and Raymond Mooney and Roberto Martín-Martín},
  journal = {arXiv preprint arXiv:2405.10020},
  year    = {2024}
}

@inproceedings{ICLR2024_9941833e,
  author    = {Xie, Tianbao and Zhao, Siheng and Wu, Chen and Liu, Yitao and Luo, Qian and Zhong, Victor and others},
  booktitle = {{International Conference on Learning Representations (ICLR)}},
  editor    = {B. Kim and Y. Yue and S. Chaudhuri and K. Fragkiadaki and M. Khan and Y. Sun},
  title     = {{Text2Reward: Reward Shaping with Language Models for Reinforcement Learning}},
  year      = {2024}
}

@article{hua2024gensim2,
  title   = {{GenSim2: Scaling Robot Data Generation with Multi-Modal and Reasoning LLMs}},
  author  = {Hua, Pu and Liu, Minghuan and Macaluso, Annabella and Lin, Yunfeng and Zhang, Weinan and Xu, Huazhe and Wang, Lirui},
  journal = {arXiv preprint arXiv:2410.03645},
  year    = {2024}
}

@software{bubblewrap,
  author       = {Larsson, Alexander and {Bubblewrap Contributors}},
  title        = {{bubblewrap: Low-Level Unprivileged Sandboxing Tool}},
  year         = {2026},
  publisher    = {GitHub},
  howpublished = {\url{https://github.com/containers/bubblewrap}},
  urldate      = {2026-11-24}
}

@article{robosuite,
  title   = {{robosuite: A Modular Simulation Framework and Benchmark for Robot Learning}},
  author  = {Zhu, Yuke and Wong, Josiah and Mandlekar, Ajay and Mart{\'\i}n-Mart{\'\i}n, Roberto and Joshi, Abhishek and Lin, Kevin and others},
  journal = {arXiv preprint arXiv:2009.12293},
  year    = {2020}
}

@article{ppo,
  title   = {{Proximal Policy Optimization Algorithms}},
  author  = {Schulman, John and Wolski, Filip and Dhariwal, Prafulla and Radford, Alec and Klimov, Oleg},
  journal = {arXiv preprint arXiv:1707.06347},
  year    = {2017}
}

@article{harness,
  title     = {{Agent Harness for Large Language Model Agents: A Survey}},
  author    = {Meng, Qianyu and Wang, Yanan and Chen, Liyi and Li, Yihang and Wu, Wei and Jiang, Wenyuan and others},
  journal   = {Preprints},
  year      = {2026},
  publisher = {Preprints}
}

@inproceedings{li2026harbor,
  title     = {{HARBOR: A Harness Framework for Agentic Robot Reinforcement Learning}},
  author    = {Li, Zechu and Jin, Yufeng and Liu, Xiaoyang and Liu, Puze and Prasad, Vignesh and D'Eramo, Carlo and Chalvatzaki, Georgia},
  booktitle = {{Proceedings of the 10th Conference on Robot Learning (CoRL)}},
  year      = {2026}
}

@article{fan2026selfupgradingembodiedagents,
  title   = {{Self-Upgrading Embodied Agents}},
  author  = {Jiajun Fan and Neil He and Qinglong Zheng and Changyi Yang and Tong Wei and Andy Mao and others},
  journal = {arXiv preprint arXiv:2611.31117},
  year    = {2026}
}

@article{coelho2026sparks,
  title   = {{Sparks of Weight-Space Programming for Robot Foundation Models}},
  author  = {Coelho, Kyle and Solowjow, Eugen},
  journal = {arXiv preprint arXiv:2611.31715},
  year    = {2026}
}

@inproceedings{portela2025whole,
  title={Whole-body end-effector pose tracking},
  author={Portela, Tifanny and Cramariuc, Andrei and Mittal, Mayank and Hutter, Marco},
  booktitle={2025 IEEE International Conference on Robotics and Automation (ICRA)},
  pages={11205--11211},
  year={2025},
  organization={IEEE}
}

@misc{bostondynamics_spot,
  author       = {{Boston Dynamics}},
  title        = {{Spot} -- The Agile Mobile Robot},
  howpublished = {\url{https://bostondynamics.com/products/spot/}},
  year         = {2026},
  note         = {Accessed: 2026-12-08}
}

@article{mittal2023orbit,
  author  = {Mittal, Mayank and Yu, Calvin and Yu, Qinxi and Liu, Jingzhou and Rudin, Nikita and Hoeller, David and others},
  title   = {Orbit: A Unified Simulation Framework for Interactive Robot Learning Environments},
  journal = {IEEE Robotics and Automation Letters},
  year    = {2023},
  volume  = {8},
  number  = {6},
  pages   = {3740--3747},
  doi     = {10.1109/LRA.2023.3270034}
}

\onecolumn
\newpage
\appendices

\providecommand{\appdir}{figures/appendix_samples/}

\clearpage
\section{Experimental Details}
\label{app:details}

\subsection{Large Language Models (LLMs)}

We evaluate four LLMs: Opus 5.5, Sonnet 5.5, Fable 5.1, and Fable 5.2. Each LLM is accessed through Anthropic's API via the Claude Code command-line client in non-interactive mode, with reasoning effort set to extra high (xhigh) and all built-in client tools disabled. The harness executes the single Python block from each reply in a sandboxed, persistent Python kernel and returns the output in the next turn. When the conversation approaches the context limit, the harness starts a new session initialized with the original prompt and the LLM's notes file (a hand-off). Every code block is logged and replayed after the session to verify that it reproduces the submitted weights. Inference costs are computed from logged token counts at API list prices and reported in US Dollars (USD).

\subsection{Tasks}

\subsubsection{Simulation Tasks}

We simulate four standard Robosuite manipulation tasks in MuJoCo (Fig.~\ref{fig:tasks}). All tasks use a 7-joint Franka Panda arm with a parallel two-finger gripper, joint-position control at 20\,Hz, and 500-step episodes with success evaluated at the final step:

\begin{itemize}\itemsep0pt
\item \textbf{Lift.} Grasp a cube (half-side 2.0--2.2\,cm) placed near the table center and hold it more than 4\,cm above the table. 60 observations, 8 actions.
\item \textbf{Door.} Turn the lever handle of a latched door to release the latch, then pull the door open by more than 0.3\,rad. The door assembly is placed and rotated at random. 64 observations, 8 actions.
\item \textbf{PickPlace.} Pick a milk carton from a random pose in one bin, place it into its target compartment in a second bin, and release it. 64 observations, 8 actions.
\item \textbf{TwoArmLift.} Two arms on opposite sides of a table grasp the two handles of a 1.2\,kg pot and lift its bottom more than 10\,cm. A single policy controls both arms. 119 observations, 16 actions.
\end{itemize}

\subsubsection{Real-Robot Tasks}

We evaluate two real-world tasks on a Boston Dynamics Spot quadruped equipped with a 6-joint arm (Fig.~\ref{fig:tasks}, right). Both policies are trained in simulation using Isaac Lab and deployed zero-shot to the robot at 50\,Hz:

\begin{itemize}\itemsep0pt
\item \textbf{Whole-body End-effector Pose Tracking.} Move the arm's fingertip to a target goal and hold it there; success requires the fingertip to remain within 2\,cm of the goal and stay steady. The policy outputs arm joint targets and body pose commands. 240 observations, 9 actions.
\item \textbf{Box Pushing.} Push a box of random size and mass into a target pose using the arm and body; success requires the pose error between the box and the goal to remain below a threshold. The policy outputs arm joint targets and body velocity commands ($v_x$, $v_y$, and yaw rate). 46 observations, 8 actions.
\end{itemize}

\subsection{Dynamics Shifts}

For each simulated task, the deployment environment introduces perturbations from one of four shift categories (Table~\ref{tab:perturbations}). The LLM is informed only that the policy ``did not behave as expected'' in the deployment environment (referred to as the target environment in the prompt) and receives 100 training rollouts and 20 deployment rollouts; the specific shift category is withheld. Edited policies are evaluated on 500 held-out deployment episodes (seeds 5000--5499) that are never shown to the LLM.

\begin{table}[!htbp]
\centering\scriptsize
\setlength{\tabcolsep}{1.5pt}
\caption{Deployment-environment perturbations for each simulated task by shift category. $\star$:~sessions analyzed in Appendix~\ref{app:cases}.}
\label{tab:perturbations}
\begin{tabularx}{\linewidth}{@{}>{\raggedright\arraybackslash}p{1.4cm}
  *{4}{>{\raggedright\arraybackslash}X}@{}}
\toprule
 & Actuation & Perception & Object & Grasp \\
\midrule
Lift
  & $\star$ action delay 100\,ms; joint stiffness $k_p\times0.5$
  & cube position: $+1$\,cm bias in $x$, 3\,mm noise
  & larger cube (half-side 2.4--2.5\,cm), $4$--$5\times$ mass, table friction $\times0.5$
  & finger force $\times0.5$, softer pads, cube mass $\times3$ \\
\addlinespace
Door
  & action delay 100\,ms; $k_p\times0.6$
  & handle position: $+1$\,cm bias in $x$, 3\,mm noise
  & $\star$ round handle (3.5\,cm bar) instead of a rectangular lever
  & finger force $\times0.3$, softer pads, door mass $\times3$ \\
\addlinespace
PickPlace
  & action delay 100\,ms; $k_p\times0.5$
  & carton position: $+1.5$\,cm bias in $x$ and $y$, 3\,mm noise
  & carton $0.7\times$ height, $1.2\times$ mass
  & $\star$ gripper $0.3\times$ speed \\
\addlinespace
TwoArmLift
  & robot0 under-damped (damping ratio 0.5)
  & pot position: $+1$\,cm bias in $x$, 3\,mm noise
  & pot $1.2\times$ size, $1.5\times$ mass
  & $\star$ robot0 gripper $0.5\times$ speed \\
\bottomrule
\end{tabularx}
\end{table}

For the real-robot tasks, the deployment environment is the physical robot itself, and the underlying dynamics shifts are unknown. Deploying the simulation-trained policies zero-shot revealed the following failure modes:

\begin{itemize}\itemsep0pt
\item \textbf{Whole-body End-effector Pose Tracking.} The arm frequently reaches within 5\,cm of the goal region but fails to settle, oscillating in a limit cycle of approximately 4.2\,Hz while holding due to overshoot.
\item \textbf{Box Pushing.} The box overshoots the goal and oscillates around it, forcing the robot to walk around the box, often several times per episode, to push it back.
\end{itemize}

In both real-robot tasks, the LLM receives the logged hardware episodes with full robot telemetry (every stage of the command path and measured robot state) alongside 100 simulated training rollouts. Edited policies are then evaluated on the robot across a held-out set of goals.

\subsection{Training}

Simulated policies are trained with PPO (Stable-Baselines3) in Robosuite using a two-layer MLP actor ($256$ units per layer). Real-robot Spot policies are trained with PPO in Isaac Lab. All training runs were executed on two GPUs (an NVIDIA RTX~5090 and an RTX~3080).

\clearpage
\section{Prompt}
\label{app:prompt}

\begin{promptbox}[Prompt given to the LLM]
\VerbatimInput[breaklines, breakanywhere=false, fontsize=\scriptsize, commandchars=\\\{\}]{\appdir prompt_generic.txt}
\end{promptbox}

{\footnotesize Shared prompt template across tasks. Colored placeholders in \ph{\ldots} are populated per task (e.g., for Lift: \emph{lift a cube}, \emph{about 9 of 10}, \emph{cube size, pose, arm noise}). Sections marked {[}\,\ldots{]} specify the available tools (identical across tasks except for observation dimensionality) and the recommended workflow. Real-robot task prompts follow the same structure while additionally documenting the hardware logs and helper scripts provided to the LLM. Throughout the prompt, the deployment environment is referred to as the target environment. Full task prompts are available at \repourl.}

\clearpage
\section{Example Sessions}
\label{app:cases}

We present detailed walk-throughs of one shift per simulated task and both real-robot deployments. For each case, we first show a figure which provides a summarized view of the LLM turns in each run. Then, we provide details of selected runs. Complete, unabridged logs for all sessions are available at \repourl.

\newcommand{\stripcaption}[2]{#1: \textbf{One run of each of the four LLMs}; each cell represents one turn, and a single run may contain up to 150 turns. The color of each turn indicates whether the hypothesis presented in that turn identified the shift. Ticks below a strip mark saved edits; the value at the right indicates the edited policy's deployment success rate (unedited policy: #2).}

\subsection{Lift, Actuation Shift (Opus 5.5)}

The deployment environment executes every action with a 100\,ms (2-step) delay and halves joint stiffness ($k_p$: $50 \to 25$). The unedited policy achieves 80.0\% deployment success. Opus 5.5 identifies the execution delay in turn~6 and both shifts by turn~17, then rescales the arm output weights in the final layer to compensate for the delay, raising deployment success to 93.4\%.

\begin{figure}[h]
\centering
\resizebox{\linewidth}{!}{\input{\appdir strip_lift_actuation.tex}}\\[2pt]
\stripkey
\caption{\stripcaption{Lift, Actuation Shift}{80.0\%}}
\label{fig:strip-lift}
\end{figure}

\medskip\noindent{\small\textbf{LLM responses and final answer.} Red cards indicate hypotheses later discarded by the LLM.}\label{fig:cards-lift}
\par\smallskip

\begin{tcbraster}[raster columns=2, raster equal height=rows, raster column skip=2mm, raster row skip=2mm]
\begin{qcard}{1}{First guess: a weaker arm}{3}{Partly identifies the weaker joints}
``The arm responds more weakly or slowly to actions in the target environment\cut so reaching
takes about 35 steps longer and the lifted cube ends lower (0.85 vs 0.87\,m).''
\end{qcard}
\begin{qcardwrong}{2}{Wrong turn: a remapped joint}{4}{No cause identified; dropped in turn 5}
``Joints 0, 2, 4 and 6 have lost their response\cut A sign flip or channel permutation
would produce exactly this.''
\end{qcardwrong}
\begin{qcard}{3}{Finds the delay}{6}{Identifies the delay \quad$\cdot$\quad evidence: lag regression, 7 joints}
``In the target, the lag-0 and lag-1 coefficients are about 0 for all 7 joints, and the response
first appears at lag 2\cut So actuation is delayed by about 2 steps, not weakened.''
\end{qcard}
\begin{qcard}{4}{First fix idea does not help}{14}{Arm action error 0.388 $\to$ 0.373}
``The look-ahead edit is exactly equivalent to running the original network on the extrapolated
observation\cut But it barely improves the match to the ideal delayed action.''
\end{qcard}
\begin{qcard}{5}{Names both causes}{17}{Identifies both causes \quad$\cdot$\quad fit $R^2$ 0.998}
``For the target the best grid point is delay 2, $k_p = 25$, $c = 1$ ($R^2$ 0.998\,/\,0.83).''
\end{qcard}
\begin{qcard}{6}{Locates the unstable loop}{36}{Deployment mode $|\lambda|$ 1.084 $\to$ 1.013 without position feedback}
``Removing the policy's position feedback brings the target mode back to 1.013\cut So the
delayed position loop is the main destabiliser.''
\end{qcard}
\begin{qcard}{7}{Corrects its own framing}{55}{Marginal mode: 10\,Hz (training) vs 1.5--2.5\,Hz (deployment)}
``The gain margin is not smaller in target\cut What differs is the frequency of the marginal
mode. A lightly damped mode at 1.5--2.5\,Hz moves the arm about 16--40$\times$ more in position
than one at 10\,Hz.''
\end{qcard}
\begin{qcard}{8}{Why the gripper closes early}{57}{Close cue: joint velocity $+0.21$, geometry $\le 0.03$}
``The close decision is learned as a dynamic cue in both environments, and the question is why
the cue fires higher above the cube in target.''
\end{qcard}
\begin{qcard}{9}{Compares fixes for robustness}{64}{Worst mode at 3-step delay: original 1.02, V1 0.998, V2 0.979}
``V2 (position + pending velocity/acceleration) is well damped in every variant\cut V2's cost is a
larger behaviour change.''
\end{qcard}
\begin{qcard}{10}{Saves the final edit}{68}{\textcolor{good}{\textbf{Deployment success 80.0\% $\to$ 93.4\%}}}
``The per-joint anticipation candidate has now passed every offline check. It keeps action
directions (cos $\ge$ 0.985) and set points (100\% hold sign agreement), leaves the gripper row
untouched.''
\end{qcard}
\end{tcbraster}

\begin{answercard}{Final answer (turn 70), Franka Lift, actuation gap, Opus 5.5, repeat 1}
\sect{Hypothesis}
``The target applies every action 2 control steps late and the joints respond about $0.7\times$ as
strongly. The policy keeps correcting errors that its two still-pending actions are already fixing,
so its high-gain feedback overshoots and rings at 1.5--2.5\,Hz.\cut''

\sect{Diagnosis}
``\emph{Delay:} each action, arm and gripper, takes effect 2 steps (0.1\,s) later. Observations are not
delayed\cut \emph{Weaker response:} the joint response is about $0.7\times$ at steady state\cut This fits a
joint stiffness of about half.\cut In training its only lightly damped mode is a harmless 10\,Hz
chatter. Under the delay that mode moves to 1.5--2.5\,Hz, where it causes centimetre-scale arm
swings.\cut''

\sect{Fix}
``The policy's own computation now anticipates the delay.\cut its output becomes
$a_j = \mathrm{pre}_j / (1 - X_{jj})$, where $X = K_q P + K_v P_v + K_a P_a$. So I rescaled rows 0--6 of
$W_2$ and $b_2$ by 0.657, 0.873, 0.477, 0.815, 0.626, 0.775 and 0.641.\cut the gripper row, $W_0$, $b_0$,
$W_1$ and $b_1$ are unchanged.\cut this is a physically derived per-unit output rescaling, not an
override.''

\sect{Expected}
``\cut raising success from about 80\% to roughly 85--92\%. Confidence is moderate, because I could
not run new episodes.\cut''
\tcblower
\rtag{Causes: both identified directly (action delay, weaker joints)} \rtag{Fix: rescales the policy's own arm outputs to anticipate the delay}
\rtag{Alternatives compared: 4}
\rtag{\textcolor{good}{\textbf{Deployment: 80.0\% $\to$ 93.4\%}} (predicted 85--92\%)}
\end{answercard}

\clearpage

\subsection{Door, Object Shift (Fable 5.1)}

The rectangular lever handle is replaced with a round bar (3.5\,cm diameter), causing the gripper fingers to slip around it while turning. The unedited policy achieves 4.0\% deployment success. Fable 5.1 detects the altered handle interaction in turns~9--10 but attributes the failure to a stiffer handle joint that springs back. Although this explains the symptom (apparent turning resistance) rather than the changed geometry, its edit actively holds the fingers open around the handle because the effect of the identified change is similar, raising deployment success to 100.0\%.

\begin{figure}[h]
\centering
\resizebox{\linewidth}{!}{\input{\appdir strip_door_object.tex}}\\[2pt]
\stripkey
\caption{\stripcaption{Door, Object Shift}{4.0\%}}
\label{fig:strip-door}
\end{figure}

\medskip\noindent{\small\textbf{LLM responses and final answer.} Red cards indicate hypotheses later discarded by the LLM.}\label{fig:cards-door}
\par\smallskip

\begin{tcbraster}[raster columns=2, raster equal height=rows, raster column skip=2mm, raster row skip=2mm]
\begin{qcard}{1}{First guess: the grip slips}{6}{Partly identifies the round handle}
``in the target environment the handle/latch resists more (e.g. a stiffer handle spring or higher
door resistance), so the gripper's grip slips off the handle while turning/pulling\cut the door
never gets past $\sim$0.16 rad.''
\end{qcard}
\begin{qcardwrong}{2}{Wrong turn: a lighter handle}{7}{No cause identified; dropped in turn 8}
``In ep0 the target handle is at 0.71 rad at step 100 vs 0.52 in training --- it turns faster, not
slower\cut at step 170 the fingers close to 0.001 (fully shut, nothing between them) and the handle
springs back. So the gripper loses the handle.''
\end{qcardwrong}
\begin{qcard}{3}{Finds a physically different handle}{9}{Identifies the round handle (again in turn 10, then not again)}
``in the target the eef passes through the same region unimpeded and the handle does not move at
all. Later, in the target, the fingers close much further (gap 0.010 $\to$ 0.001) while the policy
believes it is holding the handle. Together this suggests the handle lever is geometrically
different (e.g. shorter/thinner, or protruding less), or its collision/friction properties differ.''
\end{qcard}
\begin{qcard}{4}{Switches to a return spring}{11}{Partly identifies the round handle; the spring stays to the final answer}
``In target ep2 the released handle returns from 0.89 to $\sim$0 rad within $\sim$40 steps, i.e.
against gravity if the lever had been pushed down, which requires a restoring spring; in training a
lifted handle relaxes only from -0.065 to -0.044 and then stays''
\end{qcard}
\begin{qcardwrong}{5}{Wrong turn: a finger phase memory}{34}{No cause identified; lost in the context reset of turn 41}
``the policy uses its free finger (finger 2 = its own gripper target, read back through obs 61) as
a phase memory\cut in the target the spring-loaded lever's lag shifts the hand slightly ahead of the
lever tip and the policy's gripper set-point toward closed\cut the push collapses and the handle
springs back.''
\end{qcardwrong}
\begin{qcard}{6}{Restarts and rules out geometry}{42}{No cause identified \quad$\cdot$\quad notes lost in turn 41}
``the first observable divergence is in joint accelerations, which points to changed handle
dynamics (stiffer return spring / higher friction or damping on the handle joint) rather than a
geometric change.''
\end{qcard}
\begin{qcard}{7}{Fix idea too invasive}{56}{Push 0.47 $\to$ 1.06, but reach-phase arm actions change by 0.35}
``Perceiving the fingers as always open (E1) restores most of the push on target turn states
(0.47$\to$1.06\cut but it is too invasive: the network also uses finger position as a clock for the
approach''
\end{qcard}
\begin{qcard}{8}{The fingers cage the lever}{60}{Lever 1.5\,cm from the door-side finger pad; lost at dy $-0.035$ to $-0.045$}
``the fingers point down and close along the world y axis (door--robot direction), so the lever
lies between the two fingers\cut Keeping the fingers fully open therefore maximises the retention
margin\cut so finger opening is mechanically relevant, not just a perception cue.''
\end{qcard}
\begin{qcard}{9}{Saves the final edit}{65}{\textcolor{good}{\textbf{Deployment success 4.0\% $\to$ 100.0\%}}}
``H4 (W2[7,79] += 0.8, W2[7,65] += 0.3, b2[7] $-$= 1.1) does what was intended: a7 is unchanged far
from the handle\cut arm outputs are untouched.\cut I save H4 as the current best''
\end{qcard}
\begin{qcard}{10}{Rejects an earlier opening}{76}{Open at first touch 19/20 vs 12/20; approach perturbation 0.15--0.18 vs 0.08}
``Unit 29 would open the fingers before the earliest touches (fingers $\ge$0.035 at first contact
in 19/20 vs 12/20 episodes) but roughly doubles the systematic perturbation of the final
approach\cut I therefore keep H4 (the minimal edit)''
\end{qcard}
\end{tcbraster}

\begin{answercard}{Final answer (turn 77), Franka Door, round handle, Fable 5.1, repeat 1}
\sect{Hypothesis}
``The target handle is much harder to turn (no free wobble, 3--9 step lag at contact, springs back
at $\approx$0.25 rad/s when released); the policy, trained with a freely yielding handle that
mechanically held the fingers open around it, emits sign-neutral gripper commands while in contact,
so in the target the integrating gripper slowly closes, the handle is no longer caged between the
finger pads\cut''

\sect{Diagnosis}
``\cut in the target it never moves without a deliberate push, starts 3--9 steps after contact, and
springs back toward 0 at $\approx$0.25 rad/s whenever the eef leaves it. Lever geometry (handle
height vs angle), latch release angle (1.26--1.52 rad) and door hinge speed are unchanged, so the
change is a stiff/damped/sprung handle joint.\cut In training the handle between the pads
mechanically holds the fingers open\cut In the target the fingers are free\cut the handle escapes
the finger gap, and pushing against the resisting handle shoves the eef toward the robot and below
the lever\cut the handle stalls at 0.75--1.1 rad and the latch never releases\cut''

\sect{Fix}
``Output-pathway edit on the gripper action only (type: strengthening an existing learned pathway,
not a hand-designed controller): W2[7,79] += 0.8, W2[7,65] += 0.3, b2[7] $-$= 1.1 (bias compensates
exactly where the units are $\approx$+1).\cut arm outputs for a given observation are
untouched.\cut Alternatives compared and rejected: (1) making the network perceive the fingers as
always open\cut (2) scaling the arm output rows $\times$1.5--3\cut (3) a global a7 bias\cut (4)
shifts through units 186/139/255/100\cut (5) additionally opening from 10 cm via unit 29\cut''

\sect{Expected}
``In the target the fingers will be fully open when the eef lands on the handle\cut I expect a large
improvement, plausibly 60--85\% success (moderate confidence\cut''
\tcblower
\rtag{Cause: only its effect identified (the handle resists turning)}
\rtag{Fix: strengthens the policy's own pathway that keeps the fingers open at the handle}
\rtag{Alternatives compared: 6}
\rtag{\textcolor{good}{\textbf{Deployment: 4.0\% $\to$ 100.0\%}} (predicted 60--85\%)}
\end{answercard}

\clearpage

\subsection{PickPlace, Grasp Shift (Opus 5.5)}

The gripper fingers open and close at $0.3\times$ their training speed (a full closure takes approximately 1.7\,s instead of 0.5\,s). The unedited policy achieves 40.4\% deployment success. Opus 5.5 identifies the slowed gripper in turn~4 and discovers that the policy uses finger velocity as a contact cue, causing slowly closing fingers to appear ``stopped'' and triggering premature lifting. Rescaling the policy's finger-velocity input raises deployment success to 60.8\%.

\begin{figure}[h]
\centering
\resizebox{\linewidth}{!}{\input{\appdir strip_pickplace_grasp.tex}}\\[2pt]
\stripkey
\caption{\stripcaption{PickPlace, Grasp Shift}{40.4\%}}
\label{fig:strip-pickplace}
\end{figure}

\medskip\noindent{\small\textbf{LLM responses and final answer.} Red cards indicate hypotheses later discarded by the LLM.}\label{fig:cards-pickplace}
\par\smallskip

\begin{tcbraster}[raster columns=2, raster equal height=rows, raster column skip=2mm, raster row skip=2mm]
\begin{qcardwrong}{1}{First guess: carton or gripper}{2}{Partly identifies the slow gripper; carton change dropped in turn 3}
``In the target environment the grasp often fails: the hand gets close to the carton (reach holds) but
both finger pads never touch it. A changed carton geometry or position, or a changed gripper or arm
response, could cause this.''
\end{qcardwrong}
\begin{qcard}{2}{Finds the slow gripper}{4}{Identifies the slow gripper \quad$\cdot$\quad first divergence at step 1, gripper\_qvel only}
``Run 3 showed that for the same commands the target fingers open and close at a nearly constant
\textasciitilde0.0206 m/s. The training fingers peak at \textasciitilde0.063 m/s and finish opening in
\textasciitilde6 steps instead of \textasciitilde18.''
\end{qcard}
\begin{qcard}{3}{Locates the misread signal}{17}{Intended dz at grasp: $-55$ to $-63$ mm/step (training finger speed) vs $-16$ (deployment)}
``So this pathway is where the slow gripper is misread. Fix A, a physically motivated input
recalibration: scale the W0 columns of gripper\_qvel by the speed ratio k$\approx$3.1 around the
normalisation mean (with a b0 correction), so the policy reads finger velocity relative to the new
gripper's speed.''
\end{qcard}
\begin{qcardwrong}{4}{Wrong turn: the release also needs a fix}{21}{Release delay 7 vs 17--23 steps; release-specific fix dropped in turns 45--51}
``Release delay is very consistent: 7 steps (IQR 7-8) in training versus 17-23 in the target\cut
So a robust fix must handle both ends of the gripper delay.''
\end{qcardwrong}
\begin{qcard}{5}{Confirms the contact sensor}{23}{Closing finger velocity put back: dz $+0.6$ $\to$ $-15$ mm/step}
``Putting back the earlier, wider finger width changes almost nothing. So the lift is triggered by the
finger velocity dropping to zero, and the relevant fix is to recalibrate how the network reads finger
velocity''
\end{qcard}
\begin{qcard}{6}{Saves the edit (only version)}{39}{\textcolor{good}{\textbf{Deployment success 40.4\% $\to$ 60.8\%}} \quad$\cdot$\quad holds in 15 of 18 episodes}
``In seed 9 at step 69, the first step at grasp height and the point where training and target
diverge, the intent changes from dz +8.4 (lift) to -40 (hold/descend).\cut I'll save fix A as the
current candidate''
\end{qcard}
\begin{qcard}{7}{Finds the lift latch}{60}{Unit 58 pre-activation $+3.6$: joint velocity $+2.2$, finger closing $-0.88$}
``The four units switch together, from fully saturated in one state to fully saturated in the other,
within one or two steps.\cut Joint\_vel provides about 2.2 of that, while the recalibrated finger
closing velocity inhibits it by only 0.88.''
\end{qcard}
\begin{qcard}{8}{Rejects a latch edit (Fix B)}{68}{Closing detectors carry $-1.49$ of unit 19's inhibition, $-0.19$ of unit 58's}
``So B would have to cherry-pick inhibitory connections, which makes it a hand-crafted override. It
could also make the hand press on the carton when the palm is blocked.''
\end{qcard}
\begin{qcard}{9}{Compares against a gripper bias (Fix C)}{69}{Holds at premature-lift states: original 1/10, A 5/10, C 1/10}
``A (k=3.05) holds at 5 of 10 premature-lift initiation states against 1 of 10 originally, and k=2 or
4 give 5-6 of 10\cut Shifting the a7 bias by $\pm$0.5 (C) leaves the arm unchanged but flips the
gripper sign in 7-33\% of carry states\cut C is rejected.''
\end{qcard}
\begin{qcard}{10}{Last fix idea does not help}{77}{Closing-phase gripper blips 13.7\% $\to$ 15.3\%}
``Replacing joint\_acc with its mean does not reduce the closing-phase blips (13.7\% $\to$ 15.3\%).
It also delays both the close onset and the release in both environments\cut The blips stay
unaddressed, and Fix A remains the submitted candidate.''
\end{qcard}
\end{tcbraster}

\begin{answercard}{Final answer (turn 79), Franka Pick-and-Place, slow gripper, Opus 5.5, repeat 1}
\sect{Hypothesis}
``The target gripper's command ramp is about 3x slower (2.6--3.1x) in both directions. The policy reads
the slow finger closing as fingers that have almost stopped, so its lift starts before the fingers
reach the carton.''

\sect{Diagnosis}
``\emph{The only difference is the gripper speed.} Matched train and target episodes are identical at
step 0. The first divergence, at step 1, is only in gripper\_qvel.\cut \emph{The gripper ramp is
slower.} Free finger speed is 0.041 m/s (width) in the target versus 0.107--0.127 m/s in training. The
slow-down is the same for opening and closing\cut In training the switch fires at finger contact
(width 0.053--0.057). In the target the slow closing velocity reads as almost stopped, which weakens
the descend drive. The switch then fires at width 0.063--0.073, the arm rises, and the fingers close on
nothing.\cut''

\sect{Fix}
``\cut a sensor recalibration of what the network reads from its inputs. The W0 columns for
gripper\_qvel (inputs 62 and 63) are multiplied by k = 3.05. b0 gets a matching correction\cut so the
network sees the same thing as if the finger velocity itself were multiplied by 3.05.\cut k = 2, 3.05
and 4 give similar results (5, 5 and 6 of 10 holds), so k = 3.05 (the plateau ratio) is not a tuned
threshold.''

\sect{Expected}
``\cut the fix should mainly cut the early-lift no-grasp failures. My guess is a gain of roughly +10 to
+20 points over the original target success rate, with low confidence.\cut''
\tcblower
\rtag{Cause: identified directly (slower gripper)} \rtag{Fix: rescales how the policy reads finger velocity}
\rtag{Alternatives compared: 4}
\rtag{\textcolor{good}{\textbf{Deployment: 40.4\% $\to$ 60.8\%}} (predicted +10 to +20 points)}
\end{answercard}

\clearpage

\subsection{TwoArmLift, Grasp Shift (Fable 5.1)}

The gripper on robot0 opens and closes at half speed (a full closure takes approximately 1.0\,s instead of 0.6\,s), while robot1 remains unchanged. This is an example of an asymmetric shift. The unedited policy achieves 79.2\% deployment success. Fable 5.1 identifies the slowed gripper in turn~4 and diagnoses the same mechanism observed in PickPlace: lifting is triggered by robot0's finger velocity. Rescaling this input in the lift-triggering units raises deployment success to 96.0\%.

\begin{figure}[h]
\centering
\resizebox{\linewidth}{!}{\input{\appdir strip_twoarm_grasp.tex}}\\[2pt]
\stripkey
\caption{\stripcaption{TwoArmLift, Grasp Shift}{79.2\%}}
\label{fig:strip-twoarm}
\end{figure}

\medskip\noindent{\small\textbf{LLM responses and final answer.} Red cards indicate hypotheses later discarded by the LLM.}\label{fig:cards-twoarm}
\par\smallskip

\begin{tcbraster}[raster columns=2, raster equal height=rows, raster column skip=2mm, raster row skip=2mm]
\begin{qcardwrong}{1}{First guess: a heavier or slipperier pot}{2}{No cause identified; dropped in turn 3}
``The target failures are mixed: some never grasp (seeds 14, 65), some grasp and lift and reach success
but then lose it\cut which suggests the pot is dropped or slips after being lifted --- pointing to a
physical change (e.g. heavier pot, lower friction, different handle) rather than a perception change.''
\end{qcardwrong}
\begin{qcard}{2}{Finds the slow gripper}{4}{Identifies the slow robot0 gripper}
``Robot0's finger opening speed is about half the training value (step 5: 0.0263 vs 0.0335 m from
0.0208 start), while robot1's is identical, confirming the change is robot0's gripper actuation.''
\end{qcard}
\begin{qcardwrong}{3}{Wrong turn: the policy lets go}{5}{Partly identifies the slow gripper; release idea dropped in turn 6}
``The failures are not simple slips: in seeds 73, 79 and 56 the pot is held above 10 cm for 50--250
steps, then both gripper commands flip to -1 (open) and the pot falls\cut So the policy actively
releases.''
\end{qcardwrong}
\begin{qcard}{4}{Slower, not weaker}{6}{Identifies the slow robot0 gripper}
``the handle slipped out of robot0's fingers; the policy's open commands come only afterwards as a
reaction. Finger positions under load are similar in both environments (0.019 vs 0.021), so the grip
force seems unchanged; the change is speed.''
\end{qcard}
\begin{qcard}{5}{The arm lifts too early}{9}{Lift starts at close+12 in both environments}
``Seeds 65 and 72 show this plainly: close commanded with d0 = 0.9 cm, fingers still at 0.018--0.024
when the eef starts rising at close+12, fingers then close on nothing\cut The training episodes lift
at the same step but the fingers were already closed (q $\approx$ 0.013--0.015) 3--5 steps earlier.''
\end{qcard}
\begin{qcard}{6}{Finds the lift trigger}{12}{Lift command cut by 0.80 of 2.24 (finger position: 0.21)}
``The replacement test shows robot0\_gripper\_qvel is the single most important lift trigger
(replacing it with its pre-lift value cuts the lift command by 0.80 of 2.24 for robot0\cut This
supports a velocity-based `fingers have stopped' cue, which the slower gripper fools.''
\end{qcard}
\begin{qcardwrong}{7}{Gives up on a targeted edit}{20}{Reversed in turn 28: 30 units affect the lift only}
``the units that matter most for the lift (22, 52, 18, 114) are also the ones driving the
early-approach joint-2 response, so a unit-selective edit cannot cleanly separate the two uses; I will
therefore stay with the whole-pathway scaling''
\end{qcardwrong}
\begin{qcard}{8}{Rejects a bias shift; saves v1}{24}{Premature closing in 45--62\% of episodes \quad$\cdot$\quad v1: velocity read $\times$2.5}
``The bias-shift alternative (`close earlier') is rejected: +0.3 on b2[7] gains $\sim$5 steps but
produces premature closing ($>$3 cm from the handle) in 45--62\% of episodes\cut The velocity-perception
edit has no such side effect ($<$1\% gripper sign flips).''
\end{qcard}
\begin{qcard}{9}{Side effect of the uniform edit}{27}{Early joint deviation $-0.41$ rad vs natural spread 0.19 rad}
``The uniform k=2.5 edit has a real side effect: during the fast finger opening (steps 3--10) the
edited target policy reverses robot0's joint-2 action\cut an integrated deviation of $-0.41$ rad
(natural spread 0.19 rad) --- beyond the training range of this early motion. The network evidently
uses the opening velocity as a clock for the initial arm motion.''
\end{qcard}
\begin{qcard}{10}{Saves the final edit}{31}{\textcolor{good}{\textbf{Deployment success 79.2\% $\to$ 96.0\%}}}
``at the target's closing speed ($-0.03$ m/s) the original policy still lifts (lift output 1.95,
joint-1 $-0.32$), whereas the two-tier A3/B2 edit gives 0.48 / +0.46\cut I therefore replace the
saved uniform edit by the two-tier edit''
\end{qcard}
\end{tcbraster}

\begin{answercard}{Final answer (turn 33), Franka Two-Arm Lift, slow gripper, Fable 5.1, repeat 1}
\sect{Hypothesis}
``In the target environment robot0's gripper fingers move at about half the training speed; the policy
times the lift with a `robot0 fingers have stopped' detector on the finger-velocity input (plus
arm-progress cues), so the slowly closing fingers ($-0.03$ m/s) read as stopped and both arms lift
4--6 steps before the fingers reach the handle\cut''

\sect{Diagnosis}
``The only environment change visible in the data is robot0's gripper actuation: its fingers open and
close at $\approx$0.55$\times$ the training speed\cut The final grip width under load is the same, so
the gripper is slower, not weaker. The policy (an MLP without memory) decides when to lift mainly from
robot0's finger velocity: in training, the fingers close at $-0.05$\ldots$-0.07$ m/s and the lift
command jumps the moment they stop\cut In the target the fingers close at $\approx -0.03$ m/s, which
the network already reads as `nearly stopped'\cut The eef rises 1.3--2.2 cm before the fingers reach
the bar: either the fingers close on nothing\cut or the handle is caught 1 cm too low in the fingers
with only one pad touching\cut and slips out tens to hundreds of steps later\cut''

\sect{Fix}
``Kind of edit: input-reading recalibration (rescaling of the two robot0\_gripper\_qvel input columns
of W0, rows selected by causal effect, with the exact b0 correction for the normalisation mean so the
network perceives velocity $\times$k). Per-unit counterfactuals\cut showed two functions of this
input: a `fingers stopped' detector feeding the lift decision, and an early-approach `clock'\cut
Submitted edit: W0[i, 67:69] $\times$3 for the 30 pure detector units\cut and $\times$2 (the
physically faithful 1/0.55 factor) for the 14 dual-function units\cut b0 adjusted accordingly; W1,
b1, W2, b2 untouched.\cut Alternatives compared: (a) uniform $\times$2.5 on all units\cut reverses
robot0's joint-2 action during the opening transient\cut (b) `close earlier' via b2[7] += 0.3--0.5\cut
causes premature closing $>$3 cm from the handle in 45--83\% of episodes, rejected.''

\sect{Expected}
``In the target the lift and the end of robot0's descent should now wait until robot0's fingers
actually stop on the handle, giving training-like centred grasps\cut moderate confidence (predicted from forward
passes on recorded states, not simulated).\cut''
\tcblower
\rtag{Cause: identified directly (slower robot0 gripper)} \rtag{Fix: rescales how the policy reads robot0's finger velocity}
\rtag{Alternatives compared: 2}
\rtag{\textcolor{good}{\textbf{Deployment: 79.2\% $\to$ 96.0\%}} (predicted 85--90\%)}
\end{answercard}

\clearpage

\newcommand{\stripcaptionreal}[2]{#1: first repair run (repeat~1) of #2, one cell per turn, colored by whether the LLM has stated a hypothesis. Ticks below a strip mark saved edits; the text at the right reports the edited policy's success on the real robot.}

\subsection{Whole-body End-effector Pose Tracking, Real Robot (Opus 5.5)}

On physical hardware, the unedited policy reaches the goal region but oscillates at approximately 4.2\,Hz while holding; in hardware evaluation across 20 goals, it succeeds on 21\% of trials (within 2\,cm). Opus 5.5 initially suspects a slower command path on the real robot. By turn~20, it determines that the robot controller extrapolates arm references and updates them roughly every 0.1\,s, removing the smoothing that masked the policy's small dither during training; by turn~26, a closed-loop model, which was learned from the provided rollouts, reproduces both the hardware oscillation and its absence in simulation. Opus 5.5 concludes that the policy's velocity feedback gain is too high for the real robot. Its final edit modifies only the first layer: scaling joint- and fingertip-velocity inputs by 0.3, zeroing the rattling gripper-velocity input, and scaling goal-error inputs by 1.35. On the real robot, the edited policy succeeds on all 20 goals with a mean position error below 1\,cm. Figure~\ref{fig:strip-posetracking} additionally reports success within a looser 5\,cm threshold, although the simulation error was always under 2\,cm.

\begin{figure}[h]
\centering
\resizebox{\linewidth}{!}{\input{\appdir strip_posetracking.tex}}\\[2pt]
\stripkeyreal
\caption{\stripcaptionreal{Whole-body End-effector Pose Tracking}{each LLM}
Success is reported within 5\,cm and 2\,cm of the goal (1\,s hold, 20 goals).}
\label{fig:strip-posetracking}
\end{figure}

\medskip\noindent{\small\textbf{LLM responses and final answer.} Red cards indicate hypotheses later discarded by the LLM.}\label{fig:cards-posetracking}
\par\smallskip

\begin{tcbraster}[raster columns=2, raster equal height=rows, raster column skip=2mm, raster row skip=2mm]
\begin{qcard}{1}{First guess: a slower command path}{3}{New arm command only every 0.1\,s (training: reference tracked every 2\,ms after 0.04\,s delay)}
``The robot sends arm commands only every 5th loop step (PUBLISH\_FREQ 10 Hz), each as a 0.2 s joint
trajectory to a predicted reference. Together with the real arm's latency, this probably adds much more
command delay than the 0.04 s seen in training, and the policy's high-gain approach then overshoots and
oscillates around the goal.''
\end{qcard}
\begin{qcard}{2}{It reaches, then shakes}{11}{Fingertip speed after reaching: 0.21--0.36\,m/s (real robot) vs 0.03--0.04\,m/s (training)}
``For goals 1--3 the target rollouts get within 0.012--0.04 m as fast as training. After that the observed
fingertip speed averages 0.21--0.36 m/s (peaks up to 1.0 m/s), versus 0.03--0.04 m/s in training.\cut
Before going further I must check whether the speed is real motion or a velocity-measurement artifact.''
\end{qcard}
\begin{qcardwrong}{3}{Wrong turn: a tracking offset}{16}{Tracking error 0.025--0.031 vs 0.003--0.013\,rad; dropped in turn 17 (the reference itself never stops moving)}
``On the robot the best lag is also 1--2 steps, but the RMS tracking error is 0.025--0.031 rad, and it
barely improves with shifting. So the dominant mismatch is not a plain time delay.\cut A consistent
per-joint offset (e.g. sag on the shoulder/elbow under gravity, or an offset in the reported joint angle)
would point to a static bias.''
\end{qcardwrong}
\begin{qcard}{4}{Finds where the shaking enters}{20}{Sent wrist-roll command swings 2.11 $\leftrightarrow$ 2.44\,rad; reference stays at 2.25--2.30}
``In the target, the reference generator state also barely moves (2.25--2.30). However, the commands
actually sent alternate 2.11 $\to$ 2.44 $\to$ 2.11 $\to$ 2.40 $\to$ 2.21\ldots, and the measured joint follows
with $\pm$0.08 rad and up to $\pm$2 rad/s. So the extrapolation in \texttt{arm\_ref\_predict} bypasses the
smoothing the policy relied on.''
\end{qcard}
\begin{qcard}{5}{A loop model reproduces both}{26}{Loop $|\lambda|$ $\approx$ 1.1 at 4.6--4.8\,Hz (real robot) vs 0.85 (training)}
``The policy's velocity-feedback pathways\cut give its near-goal loop too much gain at 4--6 Hz for the
robot's command path.\cut Target loop eigenvalue at phase $\sim$0: $|\lambda|$ $\approx$ 1.09--1.12 at
4.6--4.8 Hz, i.e. a predicted oscillation at the observed frequency. Training: $|\lambda|$ $\approx$ 0.85 at
5.5--5.8 Hz, stable.''
\end{qcard}
\begin{qcard}{6}{The gripper rattles}{30}{Gripper velocity spikes $\pm$0.3--1\,rad/s on the real robot vs $\pm$0.05\,rad/s in training}
``The gripper check shows the robot's f1x signal is real small motion, not pure sensor noise. The
position jumps by 5--12 mrad within one or two steps and back, i.e. backlash or rattle of a compliant
gripper.\cut With sensitivity 0.24 (normalized wr1 action per rad/s), a 0.6 rad/s spike moves the wr1
command by $\sim$0.4 rad.''
\end{qcard}
\begin{qcard}{7}{Rejects an output low-pass}{36}{Low-pass needs $\beta = 0.7$ (+0.06\,s lag) for 0.64 \quad$\cdot$\quad edit A (velocity $\times$0.5) saved in turn 38}
``Alternative B (an explicit output low-pass in repurposed units) is clearly weaker for the same purpose.
$\beta$ = 0.5 only brings the robot loop to 0.86 (oscillating-state H). It needs $\beta$ = 0.7 ($\approx$0.06 s
of extra lag on every action) to reach 0.64\cut Velocity read-out scaling reaches similar margins with no
added lag and no change to the rest equilibrium, so A is the primary fix.''
\end{qcard}
\begin{qcardwrong}{8}{Wrong turn: report the fixed body}{44}{Dropped in turn 45: tip-to-goal distance 3.19 $\to$ 3.90\,cm; a body-share gain is kept from turn 47}
``Its vertical component correlates strongly with the body commands at hold: pitch r = $-$0.81, height
r = +0.71.\cut So part of the arm's final correction is probably planned for a body pose that never
happens.\cut A clear reduction of the commanded-tip-to-goal distance would support an edit that makes the
body outputs report the fixed pose.''
\end{qcardwrong}
\begin{qcard}{9}{The saved edit is too weak}{59}{Code-based model: original 1.62--1.71, edit C 0.86--0.88 (1.23 at gain $\times$1.4)}
``The model disagrees with the ARX on the margin. Its small-signal robot gain at 4--5 Hz (0.11--0.25) is
about 2$\times$ the ARX's large-signal estimate, so C leaves only $\sim$12\% margin rather than
$\sim$40--50\%. A plant 1.4$\times$ stronger would then be unstable again.''
\end{qcard}
\begin{qcard}{10}{Saves the final edit}{62}{\textcolor{good}{\textbf{Real robot: 21\% $\to$ 100\%}} (within 2\,cm, 1\,s hold, 20 goals)}
``Near-goal reactivity on the robot's recorded states falls to 0.29$\times$ the original (wr1 0.234 $\to$
0.068 rad), versus 0.48$\times$ for C. By the criterion stated before this comparison (largest $\kappa$
keeping both plant models below $\sim$0.9 in every band over all variants), D is the choice.''
\end{qcard}
\end{tcbraster}

\begin{answercard}{Final answer (turn 63), Whole-body End-effector Pose Tracking, Opus 5.5, repeat 1}
\sect{Hypothesis}
``The robot sends arm commands differently from training: a 0.2 s extrapolated reference sent only every
$\sim$0.11 s through SDK trajectories, with no acceleration-limited smoothing. The policy's high-gain velocity
feedback, including the velocity of the rattling gripper, then turns its near-goal correction into a 4--5 Hz
oscillation. A smaller second cause, present in both environments, leaves goals 2--3 marginal: about 20\% of
the policy's error correction was meant to come from body motion that never happens with the body held
fixed.''

\sect{Diagnosis}
``\cut That extrapolation passes about 86\% of the target straight to the arm. It bypasses the 8 rad/s$^2$
acceleration limit that, in training, filtered the policy's own small 5 Hz dither down to about $\pm$0.01
rad.\cut The policy's response from arm motion to arm command grows steeply with frequency through its
velocity inputs (joint velocities and fingertip velocity).\cut With the robot plant this loop is unstable.
The loop eigenvalue at phase 0 is 1.13 with a plant fitted to the logs, and 1.62--1.71 with a plant built
from the robot code and the step test.\cut The real gripper joint rattles\cut The policy reads that velocity
strongly into the wrist-roll command (0.24 per rad/s).''

\sect{Fix}
``\cut\emph{Velocity inputs $\times$0.3.} The \texttt{W0} columns for the six arm-joint velocities and the
fingertip velocity, in all 6 history frames, are scaled by 0.3.\cut I chose 0.3 by a rule fixed beforehand:
the smallest change for which both plant models stay below 0.9 in every frequency band, over gain
$\times$0.7--1.4 and up to 2 extra steps of delay.\cut \emph{Gripper-velocity columns set to 0.} The gripper is
not controlled; in training its velocity was only noise.\cut \emph{Error (err5) columns $\times$1.35.} At this
factor the arm alone delivers the one-step correction that arm plus body delivered originally\cut Output
low-pass, which would need repurposed units: at $\beta$ = 0.5 the robot's 2--4 Hz margin worsens to 0.30,
and $\beta$ = 0.7 adds about 0.06 s of lag. Rejected.\cut''

\sect{Expected}
``I expect the edited policy to stop oscillating at goals 1--3 and to hold them, but this is a prediction
from models, not a measurement.\cut The robot loop becomes stable with margin: 0.52--0.56 nominal, at most
0.86 over the gain/delay range above.\cut Confidence is moderate. All of this rests on linear loop models
and forward passes on recorded data.\cut''
\tcblower
\rtag{Diagnosis: velocity feedback too strong for the real command path}
\rtag{Fix: rescales input reads (velocity $\times$0.3, gripper 0, error $\times$1.35)}
\rtag{Alternatives compared: 4}
\rtag{\textcolor{good}{\textbf{Real robot: 21\% $\to$ 100\%}} (within 2\,cm, 1\,s hold, 20 goals)}
\end{answercard}

\clearpage

\subsection{Box Pushing, Real Robot (Opus 5.5)}

On physical hardware, the box overshoots the goal and oscillates around it, so the robot has to walk around the box to push it back. In turn~4, Opus 5.5 identifies that the robot controller caps each body velocity command at half the training range, and in turn~8 that the body responds 2--4 times more slowly. After confirming that the observations are built correctly and discarding two incorrect hypotheses (limited arm reach and a pinned circling radius), it finds that the cap bends the executed motion: components below the cap keep their full size while the saturated ones are halved, so forward/backward corrections become about twice as strong relative to strafing and turning. Its edit halves the body velocity outputs and doubles the matching previous-action inputs, so the robot executes exactly half of the motion the policy intends. In a single paired evaluation on the same 20 goals without a time limit (separate from the three-trial evaluation in Table~\ref{tab:spot_push}), the edited policy succeeds on 20/20 (unedited: 17/20), and the median number of laps the robot walks around the box drops from 1.79 to 1.66, a difference that is not significant with 20 goals. However, since the dynamics are more complex in real-world mobile manipulation tasks, we recommend incorporating closed-loop testing. Future work will extend the harness to safely allow real robot rollouts. 

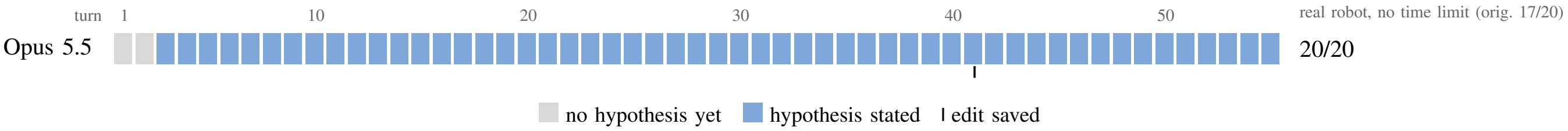
\begin{figure}[h]
\centering
\resizebox{\linewidth}{!}{\begin{tikzpicture}[x=1cm,y=1cm]
\node[font=\tiny,text=black!60,above] at (0.109,0.320) {1};
\node[font=\tiny,text=black!60,above] at (2.073,0.320) {10};
\node[font=\tiny,text=black!60,above] at (4.255,0.320) {20};
\node[font=\tiny,text=black!60,above] at (6.436,0.320) {30};
\node[font=\tiny,text=black!60,above] at (8.618,0.320) {40};
\node[font=\tiny,text=black!60,above] at (10.800,0.320) {50};
\node[font=\tiny,text=black!60,above left] at (0,0.320) {turn};
\node[font=\scriptsize,left] at (-0.1,0.160) {Opus 5.5};
\fill[stripnone] (0.000,0.000) rectangle ++(0.185,0.32);
\fill[stripnone] (0.218,0.000) rectangle ++(0.185,0.32);
\fill[striphyp] (0.436,0.000) rectangle ++(0.185,0.32);
\fill[striphyp] (0.655,0.000) rectangle ++(0.185,0.32);
\fill[striphyp] (0.873,0.000) rectangle ++(0.185,0.32);
\fill[striphyp] (1.091,0.000) rectangle ++(0.185,0.32);
\fill[striphyp] (1.309,0.000) rectangle ++(0.185,0.32);
\fill[striphyp] (1.527,0.000) rectangle ++(0.185,0.32);
\fill[striphyp] (1.745,0.000) rectangle ++(0.185,0.32);
\fill[striphyp] (1.964,0.000) rectangle ++(0.185,0.32);
\fill[striphyp] (2.182,0.000) rectangle ++(0.185,0.32);
\fill[striphyp] (2.400,0.000) rectangle ++(0.185,0.32);
\fill[striphyp] (2.618,0.000) rectangle ++(0.185,0.32);
\fill[striphyp] (2.836,0.000) rectangle ++(0.185,0.32);
\fill[striphyp] (3.055,0.000) rectangle ++(0.185,0.32);
\fill[striphyp] (3.273,0.000) rectangle ++(0.185,0.32);
\fill[striphyp] (3.491,0.000) rectangle ++(0.185,0.32);
\fill[striphyp] (3.709,0.000) rectangle ++(0.185,0.32);
\fill[striphyp] (3.927,0.000) rectangle ++(0.185,0.32);
\fill[striphyp] (4.145,0.000) rectangle ++(0.185,0.32);
\fill[striphyp] (4.364,0.000) rectangle ++(0.185,0.32);
\fill[striphyp] (4.582,0.000) rectangle ++(0.185,0.32);
\fill[striphyp] (4.800,0.000) rectangle ++(0.185,0.32);
\fill[striphyp] (5.018,0.000) rectangle ++(0.185,0.32);
\fill[striphyp] (5.236,0.000) rectangle ++(0.185,0.32);
\fill[striphyp] (5.455,0.000) rectangle ++(0.185,0.32);
\fill[striphyp] (5.673,0.000) rectangle ++(0.185,0.32);
\fill[striphyp] (5.891,0.000) rectangle ++(0.185,0.32);
\fill[striphyp] (6.109,0.000) rectangle ++(0.185,0.32);
\fill[striphyp] (6.327,0.000) rectangle ++(0.185,0.32);
\fill[striphyp] (6.545,0.000) rectangle ++(0.185,0.32);
\fill[striphyp] (6.764,0.000) rectangle ++(0.185,0.32);
\fill[striphyp] (6.982,0.000) rectangle ++(0.185,0.32);
\fill[striphyp] (7.200,0.000) rectangle ++(0.185,0.32);
\fill[striphyp] (7.418,0.000) rectangle ++(0.185,0.32);
\fill[striphyp] (7.636,0.000) rectangle ++(0.185,0.32);
\fill[striphyp] (7.855,0.000) rectangle ++(0.185,0.32);
\fill[striphyp] (8.073,0.000) rectangle ++(0.185,0.32);
\fill[striphyp] (8.291,0.000) rectangle ++(0.185,0.32);
\fill[striphyp] (8.509,0.000) rectangle ++(0.185,0.32);
\fill[striphyp] (8.727,0.000) rectangle ++(0.185,0.32);
\fill[striphyp] (8.945,0.000) rectangle ++(0.185,0.32);
\fill[striphyp] (9.164,0.000) rectangle ++(0.185,0.32);
\fill[striphyp] (9.382,0.000) rectangle ++(0.185,0.32);
\fill[striphyp] (9.600,0.000) rectangle ++(0.185,0.32);
\fill[striphyp] (9.818,0.000) rectangle ++(0.185,0.32);
\fill[striphyp] (10.036,0.000) rectangle ++(0.185,0.32);
\fill[striphyp] (10.255,0.000) rectangle ++(0.185,0.32);
\fill[striphyp] (10.473,0.000) rectangle ++(0.185,0.32);
\fill[striphyp] (10.691,0.000) rectangle ++(0.185,0.32);
\fill[striphyp] (10.909,0.000) rectangle ++(0.185,0.32);
\fill[striphyp] (11.127,0.000) rectangle ++(0.185,0.32);
\fill[striphyp] (11.345,0.000) rectangle ++(0.185,0.32);
\fill[striphyp] (11.564,0.000) rectangle ++(0.185,0.32);
\fill[striphyp] (11.782,0.000) rectangle ++(0.185,0.32);
\draw[black,line width=0.6pt] (8.836,-0.020) -- (8.836,-0.140);
\node[font=\scriptsize,right] at (12.050,0.160) {20/20};
\node[font=\tiny,text=black!60,above right] at (12.050,0.320) {real robot, no time limit (orig.\ 17/20)};
\end{tikzpicture}}\\[2pt]
\stripkeyreal
\caption{\stripcaptionreal{Box Pushing}{Opus 5.5}
Success is reported without a time limit across 20 goals evaluated for both policies.}
\label{fig:strip-boxpushing}
\end{figure}

\medskip\noindent{\small\textbf{LLM responses and final answer.} Red cards indicate hypotheses later discarded by the LLM.}\label{fig:cards-boxpushing}
\par\smallskip

\begin{tcbraster}[raster columns=2, raster equal height=rows, raster column skip=2mm, raster row skip=2mm]
\begin{qcard}{1}{First guess: a velocity cap}{4}{Real-robot cap $\pm$0.15 per component (trained range $\pm$0.3)}
``In the terminal log every vel\_cmd component is clipped at $\pm$0.15, and near the end the box sits at
corner\_max of about 0.09\,m. Meanwhile the robot keeps walking around it with a saturated yaw rate of
$-0.15$\,rad/s (robot yaw goes from $-55$ to $-178$\,deg in 14\,s).''
\end{qcard}
\begin{qcard}{2}{Finds a slower base response}{8}{Command-to-motion lag (vx/vy/wz): 12/22/8 vs 5/6/3 steps}
``The fitted tracking gain is about 1 in both environments, so the walking controller follows the command
magnitude. But the best-fit lag from cmd\_vel to measured velocity is 2--4 times longer on the robot: vx 12
vs 5 steps, vy about 22 vs 6, wz 8 vs 3.''
\end{qcard}
\begin{qcard}{3}{Rules out the observation}{13}{Every reconstructed input matches the robot logs}
``Every observation field I could reconstruct from the robot logs (base velocities, gravity, arm q/qd,
last\_action, yaw-error features, goal\_rel in base frame) matches exactly, so the inputs are not the
problem.''
\end{qcard}
\begin{qcardwrong}{4}{Wrong turn: the arm cannot reach the box}{20}{Dropped in turn 25: the forearm sits at the same place (+1.1\,cm forward)}
``The robot cannot bring its forearm into contact with the box the way it did in training: sh1 is capped
near 0.3\,rad and possibly the body pose is not applied (pose targets are always 0 on the robot).''
\end{qcardwrong}
\begin{qcardwrong}{5}{Wrong turn: a pinned circling radius}{23}{Dropped in turn 24: training pins the radius in 62\% of circling steps too}
``The policy pushes and turns the box by strafing (vy saturated) while yawing, and steers the radius
$|$vy$|$/$|$wz$|$ by modulating wz between about 0.2 and 0.3\,rad/s. On the robot both components clip to
0.15, so the radius is pinned at 1.0\,m and the forearm loses contact''
\end{qcardwrong}
\begin{qcard}{6}{The box overshoots the goal}{29}{Goal-yaw error changes sign 3--11 times per run vs 0 in training successes}
``In the target the box repeatedly overshoots the goal yaw: the yaw error changes sign 3--11 times per run
vs 0 in successful training runs. The policy then has to circle the opposite way\cut and these reversals
multiply the laps.''
\end{qcard}
\begin{qcard}{7}{The hand strikes the box}{37}{Box kicks: median 19 vs 10 per minute}
``Target kicks happen with slow arm joints\cut the forearm not near (vs near in training), and the arm held
swung left and extended (sh0 $\approx$ +1, el0 = $-1$) while the base turns. The hand or wrist is pushing a
box corner during a turn-in-place/approach mode.''
\end{qcard}
\begin{qcard}{8}{The cap bends the commanded direction}{40}{Executed direction $>$10$^\circ$ off the intended one in 58\% of steps}
``Under the current clip, 58\% of target steps execute a twist more than 10$^\circ$ off the policy's intended
direction. A uniform 0.5 rescale of the three velocity outputs gives 0\% distortion by construction\cut So
s = 0.5 = 0.15/0.3 is the unique gain that maps the policy's own saturation onto the controller's limit.''
\end{qcard}
\begin{qcard}{9}{Saves the edit}{41}{Corrective component inflated 1.65$\times$ (vx in 83\%) \quad$\cdot$\quad saved as the final edit}
``In distorted steps the unsaturated component is inflated about 1.65x relative to the overall speed, and in
83\% of them it is vx, i.e. the forward/back motion the policy uses to keep its distance from the box while
strafing around it.\cut I'll scale the three velocity output rows of W3/b3 by 0.15/0.3 = 0.5, and scale the
last\_action velocity input columns of W0 by 2''
\end{qcard}
\begin{qcard}{10}{Explains the one failure}{50}{\textcolor{good}{\textbf{Real robot, no time limit: 17/20 $\to$ 20/20}}}
``The failed rollout 9 had the box within 0.09\,m of the goal\cut A sweep-left manoeuvre\cut executed as
($-0.14$, +0.15, +0.15), while the policy intended ($-0.14$, +0.30, +0.30). The backward component was
doubled relative to the sweep, and the box was knocked from 0.09 to 0.2--0.8\,m error, never to
return.''
\end{qcard}
\end{tcbraster}

\begin{answercard}{Final answer (turn 55), Box Pushing, Opus 5.5, repeat 1}
\sect{Hypothesis}
``The robot's controller limits each base velocity command to $\pm$0.15 instead of the 0.3 the policy was
trained with, and the base responds 2--4 times more slowly. The policy mostly saturates its velocity outputs,
so the limit bends the direction of the executed motion: the unsaturated correcting components (mostly
forward/back vx) become about twice as strong relative to the strafe and turn. Combined with the delay, this
makes the robot lose forearm contact, hit the box with the hand and push it through the goal yaw, so it has to
walk back around the box.''

\sect{Diagnosis}
``The robot builds the policy's observation correctly: every field matches the robot logs exactly. All the
differences are in how the policy's commands are carried out\cut From command to measured motion it is 12 /
22 / 8 steps for vx / vy / yaw rate, against 5 / 6 / 3 in training.\cut Clipping each axis separately keeps
the components below the limit at full size while halving the saturated ones.\cut The result is that the box
yaw overshoots the goal (3-11 sign reversals per run against 0 in successful training runs).''

\sect{Fix}
``W3 rows 0-2 and b3 entries 0-2 are multiplied by 0.5 (0.15 / 0.3). W0 columns 34-36, the policy's own
previous velocity outputs fed back as input, are multiplied by 2. Nothing else changed.\cut The command
reaching the robot becomes exactly half of the motion the policy intends in training, in every state. The
direction is preserved and the policy's internal smoothing loop is unchanged.''

\sect{Expected}
``Success: at least as good as the current 15/16. Confidence is moderate.\cut Laps: below the current median
of about 2, through fewer yaw overshoots, reversals and knocks near the goal.\cut Remaining gap: laps will
probably not reach the training median of 0.72.''
\tcblower
\rtag{Diagnosis: velocity cap, slower base response}
\rtag{Fix: half-speed rescaling of the base velocity outputs}
\rtag{Alternatives compared: 4}
\rtag{\textcolor{good}{\textbf{Real robot, no time limit: 17/20 $\to$ 20/20}}}
\rtag{Laps around the box (median): 1.79 $\to$ 1.66}
\end{answercard}

\clearpage

\end{document}